\documentclass[11pt,letterpaper]{article}
\usepackage[T1]{fontenc}
\usepackage{lmodern,microtype}
\usepackage[margin=1in,footskip=28pt]{geometry}
\usepackage{amsmath,amssymb,amsthm,mathtools}
\usepackage{booktabs,xcolor}
\usepackage{algorithm,algorithmic}
\usepackage[numbers,sort&compress]{natbib}
\bibpunct[\color{blue}, ]{\textcolor{blue}{[}}{\textcolor{blue}{]}}{\textcolor{blue}{,}}{n}{,}{,}
\usepackage[unicode,pdfencoding=auto,bookmarksnumbered,bookmarksdepth=2,
            colorlinks=true,allcolors=blue]{hyperref}
\hypersetup{
  pdftitle={Optimal Consistency\textendash Robustness Tradeoffs for the Learning-Augmented k-Server Problem},
  pdfauthor={Zhengbin Chen, Yunsen Liang, Xinyu Wang, Jiayi Xin},
  pdfsubject={Competitive analysis of the k-server problem with predictions},
  pdfkeywords={k-server, learning-augmented algorithms, consistency, robustness, randomization}
}
\providecommand{\doi}[1]{\href{https://doi.org/#1}{doi:\nolinkurl{#1}}}
\newtheorem{mainthm}{Theorem}[section]
\newtheorem{lemma}[mainthm]{Lemma}
\newtheorem{proposition}[mainthm]{Proposition}
\theoremstyle{definition}
\newtheorem{definition}[mainthm]{Definition}
\theoremstyle{plain}
\numberwithin{equation}{section}
\newcommand{\pre}{\eta_{\mathrm{pre}}}
\newcommand{\fin}{\eta_{\mathrm{cost}}}

\newcommand{\Aux}{\widetilde P}
\newcommand{\caux}{\widehat{\widetilde q}}
\newcommand{\ALG}{\mathrm{ALG}}
\newcommand{\cw}{\widehat w}
\newcommand{\cq}{\widehat q}
\newcommand{\cALG}{\widehat{\mathrm{ALG}}}
\newcommand{\detour}{\mathsf d}
\newcommand{\ExtCost}{\mathrm{ExtCost}}
\newcommand{\OPT}{\mathrm{OPT}}
\newcommand{\cl}{\operatorname{cl}}
\newcommand{\diam}{\operatorname{diam}}
\newcommand{\WFA}{\textup{\textsc{Wfa}}}
\newcommand{\EE}{\mathbb E}
\allowdisplaybreaks[2]

\title{\LARGE\bfseries Optimal Consistency--Robustness Tradeoffs\\[.15em]
       for the Learning-Augmented $k$-Server Problem}
\author{%
  Zhengbin Chen\thanks{Shanghai University of Finance and Economics. \texttt{zbchen2005@gmail.com}}%
  \and Yunsen Liang\thanks{Gaoling School of Artificial Intelligence, Renmin University of China. \texttt{miraclysyunsenl@gmail.com}}%
  \and Xinyu Wang\thanks{Shenzhen International Graduate School, Tsinghua University. \texttt{xy-w26@mails.tsinghua.edu.cn}}%
  \and Jiayi Xin\thanks{National University of Singapore. \texttt{xinjiayi@u.nus.edu}}%
}
\date{}

\makeatletter
\renewcommand{\@maketitle}{%
  \begin{center}
    {\@title\par}
    \vskip 1em
    {\large\begin{tabular}[t]{c}\@author\end{tabular}\par}
  \end{center}\vskip .3em}
\makeatother

\begin{document}
\maketitle

\begin{abstract}
We study the consistency--robustness tradeoff for the $k$-server problem on arbitrary metric spaces with one predicted server index per request. Exact consistency requires the algorithm to match the offline optimum whenever the predicted moves form an optimal solution. We prove that the optimal worst-case competitive ratio under exact consistency is $2k-1$, even for randomized algorithms. For every $k\ge2$ and $\epsilon>0$, allowing a factor of $1+\epsilon$ on perfect predictions reduces the optimal worst-case ratio by $\Theta(k\min\{1,k\epsilon\})$ for deterministic algorithms and $\Theta(k\min\{1,\sqrt{k\epsilon}\})$ for randomized algorithms. The matching lower bounds hold on the line with all servers starting at one point. Both algorithms achieve these robustness bounds while keeping the expected cost at most $(1+\epsilon)\OPT+C\pre$ for every $\epsilon\ge0$, with an absolute constant $C$. Under exact consistency, linear dependence on the prefix excess $\pre$ is necessary even for a single incorrect prediction.
\end{abstract}

\section{Introduction}\label{sec:intro}
The $k$-server problem is one of the central problems in the theory of online algorithms. An algorithm controls $k$ servers in a metric space. Requests arrive one at a time, and the algorithm must move a server to each requested point unless a server is already there. The objective is to minimize the total distance traveled. On a uniform metric, this is the paging problem with a cache of size $k$.

\citet{mms} introduced the problem, proved a deterministic lower bound of $k$ on every metric with at least $k+1$ points, and conjectured that this ratio is attainable. \citet{kp} proved that the work function algorithm (\WFA) is $(2k-1)$-competitive. Recently, \citet{ckz} settled the conjecture by proving that the same algorithm is $k$-competitive. Against an oblivious adversary, \citet{oai} obtained a randomized ratio of $O(\log^2 k)$ on arbitrary metrics, matching the worst-case lower bound of \citet{bcr} up to constant factors.

Learning-augmented algorithms use predictions to improve performance while retaining worst-case guarantees. A predictor may estimate a job's processing time \citep{psk} or recommend a matching before all vertices arrive \citep{jinma}. For $k$-server, a single server index per request suffices to describe an optimal solution \citep{linder20,double}. Following these indices blindly can give an unbounded competitive ratio. When requests alternate between two initially unoccupied points, the predictor can send one server back and forth indefinitely, although two moves suffice to serve the entire sequence.

The two objectives are \emph{consistency}, the competitive ratio on perfect predictions, and \emph{robustness}, the ratio on arbitrary predictions. The DART algorithm of \citet{dart} achieves consistency $1+\epsilon$ and robustness $O(k/\epsilon)$ for $0<\epsilon\le1$ when all servers start together. Its robustness guarantee grows without bound as consistency approaches one. We determine the optimal robustness at exact consistency and the optimal order of improvement as consistency is relaxed.

\subsection{Our results}\label{sec:main}

We write $\ALG$ for the algorithm's cost and $\OPT$ for the offline optimum. Our bounds hold on arbitrary metric spaces and are independent of the metric diameter. The smoothness bounds have no additive constant. The additive term in the robustness bounds depends only on the sum $\cl(C_0)$ of pairwise distances in the initial configuration $C_0$ and vanishes for a common start.

\begin{mainthm}[Exact consistency]\label{th:end}
Under exact consistency, the optimal robustness ratio is $2k-1$ for both deterministic and randomized algorithms. A deterministic algorithm guarantees
\[
 \ALG\le(2k-1)\OPT+2\cl(C_0).
\]
The lower bound holds even on the integer line with a common start and a known horizon.
\end{mainthm}

The next two theorems give simultaneous guarantees on smoothness and robustness. We measure prediction error by the \emph{prefix excess} $\pre$, the largest excess cost on any prefix relative to a single optimal solution chosen for the full sequence.

\begin{mainthm}[Deterministic smooth tradeoff]\label{th:det}
There are positive absolute constants $c,C,B$ such that, for every $k\ge2$ and $\epsilon\ge0$, one deterministic algorithm satisfies, on every input,
\[
 \ALG\le\min\left\{(1+\epsilon)\OPT+C\pre,\;
 \bigl[2k-1-ck\min\{1,k\epsilon\}\bigr]\OPT+B\cl(C_0)\right\}.
\]
\end{mainthm}

\begin{mainthm}[Randomized smooth tradeoff]\label{th:rand}
There are positive absolute constants $c,C,B$ such that, for every $k\ge2$ and $\epsilon\ge0$, one randomized algorithm satisfies, on every fixed input,
\[
 \EE[\ALG]\le\min\left\{(1+\epsilon)\OPT+C\pre,\;
 \bigl[2k-1-ck\min\{1,\sqrt{k\epsilon}\}\bigr]\OPT+B\cl(C_0)\right\}.
\]
\end{mainthm}

Both theorems hold with $B=4$. Since $\pre\le 2\eta$ (Proposition~\ref{prop:errors-main}), both bounds also hold with $2C\eta$ in place of $C\pre$, where $\eta$ is the cumulative configuration error.

\paragraph{Optimality.}
Theorem~\ref{th:limit} shows that the two improvements over $2k-1$ are optimal up to absolute factors. For $0<k\epsilon<1$, randomization increases the best possible improvement by a factor of order $1/\sqrt{k\epsilon}$. Under exact consistency, a single incorrect server index can force expected cost at least $\OPT+\pre$ on inputs with $\pre=\eta>0$ (Proposition~\ref{prop:single}).

\subsection{Comparison with prior work}\label{sec:errors-main}
Table~\ref{tab:comparison} assumes a common start and a predicted path $P$ of cost $q_T$. For a fixed lazy optimum, consider the sum of configuration distances to $P$ and the largest excess cost of $P$ on any prefix. Minimizing these quantities separately over optima gives $\eta$ and $\pre$, respectively. The final excess $\fin=q_T-\OPT$ compares only the total costs.

\begin{table}[!htb]
\centering
\small
\setlength{\tabcolsep}{3pt}
\renewcommand{\arraystretch}{1.27}
\begin{tabular*}{\linewidth}{@{\extracolsep{\fill}}lcccc@{}}
\toprule
Algorithm & Consistency $a$ & Smoothness $E$ & Robustness $r$ & Additive term $b$\\
\midrule
$\mathrm{MIN}_{\rm det}$ \citep[Thm.~1]{antoniadis20} & $9$ & $36\eta$ & $9k$ & $0$\\
$\mathrm{MIN}_{\rm rand}$ \citep[Thm.~2]{antoniadis20} & $1+\epsilon$ & $4(1+\epsilon)\eta$ & $(1+\epsilon)k$ & $O(\mathcal D/\epsilon)$\\
DART \citep{dart} & $1+\epsilon$ & $(1+\epsilon)\fin$ & $O(k/\epsilon)$ & $0$\\
\midrule
This work, deterministic & $1+\epsilon$ & $C\pre$ & $2k-1-ck\min\{1,k\epsilon\}$ & $0$\\
This work, randomized & $1+\epsilon$ & $C\pre$ & $2k-1-ck\min\{1,\sqrt{k\epsilon}\}$ & $0$\\
\bottomrule
\end{tabular*}
\caption{Guarantees of the form $\EE[\ALG]\le\min\{a\OPT+E,\,r\OPT\}+b$. Even on perfect predictions, the bound is $a\OPT+b$. For $\mathrm{MIN}_{\rm rand}$, the configuration space has finite diameter $\mathcal D$ and $0<\epsilon\le1/4$. DART uses $0<\epsilon\le1$. Our bounds hold for all $\epsilon\ge0$.}
\label{tab:comparison}
\end{table}

The general bounds of \citet{antoniadis20} use $\OPT+4\eta$ for the cost of following predictions. Table~\ref{tab:comparison} specializes these bounds to the $k$-competitive \WFA{} \citep{ckz}. Here $P$ is feasible, so the same combination rules can use $q_T$ directly, giving error terms $9\fin$ and $(1+\epsilon)\fin$ for the deterministic and randomized algorithms, respectively \citep[Theorems~6--7]{antoniadis20}.

\paragraph{Prefix excess and cumulative error.}
Two paths can incur identical movement costs while their configurations remain far apart. On a family of two-server instances with distinct requests, $\OPT=n+3$ and $\eta=4n^2+3$, yet $\pre=1$ (Proposition~\ref{prop:errors-main}). Our bound at exact consistency gives expected cost at most $\OPT+O(1)$.

\paragraph{Prefix excess and final excess.}
At exact consistency and optimal robustness $2k-1$, our coefficient of $\pre$ is independent of $k$. Under the same requirements, even on the line with a common start, Theorem~\ref{th:positive} gives
\[
 \EE[\ALG]\le\OPT+C_{\rm cost}\fin\ \text{ on every input}
 \quad\Longrightarrow\quad C_{\rm cost}\ge k-1 .
\]

\paragraph{Robustness.}
DART guarantees $\EE[\ALG]\le(1+\epsilon)q_T$ \citep[Theorem~5.3]{dart}. For fixed $k$, every algorithm satisfying this guarantee on all inputs has a robustness ratio that diverges as $\epsilon\downarrow0$ (Theorem~\ref{th:direct}). Our ratio stays at most $2k-1$ throughout.

\subsection{Related work}\label{sec:related}

\paragraph{The $k$-server problem.}
Double Coverage achieves the optimal deterministic ratio $k$ on the line and on trees \citep{line,tree}. On arbitrary metrics, \citet{ckz} proved the same ratio for the work function algorithm \citep{cl,kp} using a determinant potential. We extend this potential to prescribed terminal configurations.
For randomized $k$-server on $n$ sites, \citet{bbmn} obtained a ratio polylogarithmic in $n$. \citet{cc} achieved a polylogarithmic ratio in polynomial time. On hierarchically separated trees, multiscale entropic regularization gives an $O(\log^2 k)$ bound \citep{bcllm}. On the uniform metric with $k+1$ sites, the optimal randomized ratio is the harmonic number $H_k$ \citep{pagingclassic,partition}. With the same number of sites, \citet{bcr} constructed metrics requiring $\Omega(\log^2 k)$. \mbox{\citet{oai}} matched this lower bound with an $O(\log^2 k)$-competitive algorithm for arbitrary metrics against an oblivious adversary.

\paragraph{Learning-augmented $k$-server and metrical task systems.}
On the line, $\lambda$-Double Coverage uses the prediction to set the relative speeds of the two servers bracketing a request \citep{linder20,double}. As $\lambda\downarrow 0$, consistency approaches one and the robustness bound $\sum_{j=0}^{k-1}\lambda^{-j}$ diverges. The tradeoff lower bounds of \citet{double} apply to deterministic algorithms with restricted memory and assume local consistency for $k>2$.
On arbitrary metrics, the predicted moves define a path of cost at most $\OPT+2\eta$ in configuration space \citep{linder20}. Algorithms for metrical task systems can switch between this path and that of a competitive algorithm \citep{antoniadis20,antoniadis}. The randomized method of \citet{bb} incurs a diameter-dependent additive term. DART \citep{dart} uses the distance between the paths to decide when to switch. Other work studies multiple predictors \citep{mixing}, infrequent predictions \citep{abdel}, and dual predictions \citep{dual}.

\paragraph{Learning-augmented algorithms.}
Consistency--robustness tradeoffs arise in ski rental and scheduling \citep{psk,wz}, secretary problems \citep{selection}, two-stage bipartite matching \citep{jinma}, online knapsack \citep{knapsack}, and online metric matching \citep{ali}. Algorithms can use predictions of future requests, such as next access times in caching \citep{lv,rohatgi,wei,paging}, locations in online TSP on the line \citep{tsp}, and terminals in online Steiner tree \citep{steiner}. Advice about an optimal solution can guide decisions in online covering \citep{bms} and facility location \citep{facility}. Frequency predictions guide the design of streaming sketches \citep{frequency} and binary search trees \citep{searchtree}, while predicted ranks can reduce the number of comparisons in sorting \citep{sorting}. See \citet{mv} for a survey.

\section{Preliminaries}\label{sec:setup}
\subsection{The \texorpdfstring{$k$}{k}-server problem and predictions}
Fix $k\ge2$ and a metric space $(\mathcal M,d)$. A configuration is a multiset of $k$ points. For $X=\{x_1,\ldots,x_k\}$ and $Y=\{y_1,\ldots,y_k\}$, write
\[
 D(X,Y)=\min_{\pi\in S_k}\sum_{i=1}^k d(x_i,y_{\pi(i)}),
 \qquad
 \cl(X)=\sum_{1\le i<j\le k}d(x_i,x_j).
\]

The first quantity is the minimum matching distance. The second is the clique weight, the sum of all pairwise distances. Summing the triangle inequalities along a matching shows that $\cl$ is $(k-1)$-Lipschitz in $D$. We write $\ell=k-1$.

The algorithm starts at $C_0$ and receives requests $r_1,\ldots,r_T$ one at a time. At time $t$ it must choose $C_t$ containing $r_t$ and pay $D(C_{t-1},C_t)$. We write $\ALG_t$ for its cumulative cost, $\ALG=\ALG_T$ for its total cost, and $\OPT$ for the minimum total cost with advance knowledge of the requests. All requests and predictions are fixed independently of the algorithm's random choices.

\begin{definition}[Server-index predictions]\label{def:pred}
A path is \emph{lazy} if it stays still on a hit and moves a single server directly to the request on a miss. The predictor maintains a labeled copy of the servers starting from $P_0=C_0$. Together with request $r_t$ it supplies an index $i_t\in[k]$. On a miss in $P_{t-1}$, server $i_t$ moves to $r_t$. On a hit the index is ignored. Write $P_t$ for the resulting configuration and $q_t$ for the cumulative cost, with $q_0=0$. Predictions are \emph{perfect} if $q_T=\OPT$.
\end{definition}

\begin{definition}[Consistency and robustness]\label{def:cr}
An algorithm is \emph{$(1+\epsilon)$-consistent} if $\EE[\ALG]\le(1+\epsilon)\OPT$ on every perfectly predicted input. The parameter $\epsilon\ge0$ is the consistency slack, with $\epsilon=0$ giving \emph{exact consistency}. The algorithm is \emph{$r$-robust} if $\EE[\ALG]\le r\OPT+b_{C_0}$ on every input. The additive term may depend only on $k$, $\epsilon$ and the pairwise distances in $C_0$.
\end{definition}

\begin{lemma}[Lazy projection]\label{lem:projection}
A feasible path $(Z_t)_{t=0}^T$ starting at $C_0$ can be followed online by a lazy path $(C_t)_{t=0}^T$ such that, at every $t$,
\[
 \sum_{i=1}^t D(C_{i-1},C_i)+D(C_t,Z_t)
 \le \sum_{i=1}^t D(Z_{i-1},Z_i).
\]
\end{lemma}
\begin{proof}
On a hit, stay still. On a miss, move the server matched to the requested point in a minimum matching from $C_{t-1}$ to $Z_t$. The remaining edges and the triangle inequality give
\begin{equation}\label{eq:projection}
 D(C_{t-1},C_t)+D(C_t,Z_t)\le D(C_{t-1},Z_t)
 \le D(C_{t-1},Z_{t-1})+D(Z_{t-1},Z_t).
\end{equation}
Summing over the prefix proves the claim.
\end{proof}
We call this step \emph{projection} toward $Z_t$. It applies separately to each realization of a randomized algorithm. In particular, a lazy optimum exists, every lazy optimum can be encoded by server indices, and it suffices to prove lower bounds for lazy algorithms. We break ties by order of first appearance and then by server label.

\subsection{Prediction error}\label{sec:three-errors}
\begin{definition}[Prediction errors]\label{def:errors}
For a lazy optimum $O$ for the entire input, let $O_t$ and $q_t(O)$ be its configuration and cost through time $t$. Define the \emph{prefix excess} $\pre$ and the \emph{cumulative configuration error} $\eta$ by
\begin{equation}\label{eq:pre-main}
 \pre=\min_{O}\;\max_{0\le t\le T}\bigl(q_t-q_t(O)\bigr),
 \qquad
 \eta=\min_{O}\;\sum_{t=1}^T D(P_t,O_t).
\end{equation}
Each minimum ranges over all lazy optima for the full input and uses the same path on every prefix. The \emph{final excess} is $\fin=q_T-\OPT$.
\end{definition}

\begin{proposition}\label{prop:errors-main}
On every input $\fin\le\pre\le2\eta$. Each error vanishes exactly on perfect predictions. For every integer $n\ge5$, there is a two-server instance on the line with distinct requests, $\pre=1$, $\eta=4n^2+3$ and $\OPT=n+3$.
\end{proposition}

\begin{proof}
The final prefix gives the first inequality. For any fixed $O$, put $d_t=D(P_t,O_t)$. The triangle inequality bounds the excess on step $i$ by $d_{i-1}+d_i$ \citep[Lemma~16]{linder20}. Summing through $t$ gives
\begin{equation}\label{eq:follower}
 q_t-q_t(O)\le2\sum_{i\le t}d_i-d_t.
\end{equation}
Take the maximum over $t$ and then minimize over $O$.

A perfect prediction serves as its own comparator, and $\fin=0$ implies perfection. Appendix~\ref{app:separation} gives the two-server construction.
\end{proof}

\subsection{Work functions and the work function algorithm}\label{sec:model}
\begin{definition}[Work function]\label{def:work}
The work \(w_t(X)\) is the least cost of serving the prefix and then relocating
to \(X\). Initially \(w_0(X)=D(C_0,X)\), and
\[
 w_t(X)=\min_{Z\ni r_t}\{w_{t-1}(Z)+D(Z,X)\},\qquad \OPT_t=\min_X w_t(X).
\]

A path of cost $w_t(X)$ ending at $X$ is \emph{tight}. A \emph{free optimum} for the prefix is a path of cost $\OPT_t$ with no prescribed endpoint. We write $X_t^\star$ for one such endpoint containing $r_t$.
\end{definition}

Every prefix of a tight path is tight, since a cheaper prefix could be substituted. In particular $w_t(O_t)=q_t(O)$ even though $O_t$ need not minimize $w_t$.

Work is nondecreasing in time and 1-Lipschitz in \(D\). We call the initial and previously requested sites \emph{historical}. Projection before the final relocation shows that the minimum can be attained at a lazy endpoint $Z$ on historical sites. In a minimum matching from $Z$ to $X$, let $x$ be the point matched to the serving occurrence of $r_t$. Make all other matched moves before serving $r_t$. Writing $X-x+r_t$ for the replacement of this occurrence of $x$ by $r_t$ gives the equivalent recurrence
\begin{equation}\label{eq:work-exchange}
 w_t(X)=\min_{x\in X}\{w_{t-1}(X-x+r_t)+d(x,r_t)\}.
\end{equation}
The reverse inequality serves at \(X-x+r_t\) and moves just that edge.

On a miss, the work function algorithm (\WFA) \citep{kp} chooses a direct move minimizing the movement cost plus the new work at its destination configuration. On a hit it stays still. Define the extended cost and its cumulative sum by
\[
 \ExtCost_i=\max_X[w_i(X)-w_{i-1}(X)],\qquad
 \mathcal S_t=\sum_{i\le t}\ExtCost_i .
\]
The maximum is attained at an old serving endpoint. Replacing a terminal by an endpoint realizing its old work decreases its new work by at most the matching distance.

\begin{lemma}[Work function estimates]\label{lem:wfa-main}
A \WFA{} continuation from time $s$ to time $t$ with movement $W$ satisfies
\begin{equation}\label{eq:wfa}
 W+w_t(C_t)\le w_s(C_s)+\mathcal S_t-\mathcal S_s.
\end{equation}

Moreover, $\mathcal S_t-\mathcal S_s\ge2(\OPT_t-\OPT_s)$, and for every terminal configuration $X$,
\begin{equation}\label{eq:ec}
 \mathcal S_t\le(k+1)w_t(X)+\cl(C_0)-\cl(X).
\end{equation}
\end{lemma}
\begin{proof}
For $Y\ni r_i$ we have $w_i(Y)=w_{i-1}(Y)$. Thus \eqref{eq:work-exchange} gives $D(C_{i-1},C_i)=w_i(C_{i-1})-w_i(C_i)$. Bounding $w_i(C_{i-1})-w_{i-1}(C_{i-1})$ by $\ExtCost_i$ and summing gives \eqref{eq:wfa}. Starting at a free minimizer at $s$, the movement and the increase in terminal work are each at least $\OPT_t-\OPT_s$. For the pointwise estimate \eqref{eq:ec} we use the determinant representation of \citet[Theorem~2.4]{ckz}. Appendix~\ref{sec:determinant} derives the estimate together with the extension used for switching.

For arbitrary metrics, restrict a finite prefix and its queried terminals to
their finite set of sites, using separate zero-distance labels for repeated
occurrences. Lazy histories, final matchings, and the serving envelopes
preserve work and extended costs, so the finite representation argument applies.
\end{proof}
For $h$ servers starting at the same point, \eqref{eq:wfa} and \eqref{eq:ec} yield a cost at most $h$ times the prefix optimum. This also holds for $h=1$, when the unique lazy path is optimal.

\section{Exact consistency with a single switch}\label{sec:mainendpoint}
Algorithm~\ref{alg:exact} achieves the $(2k-1)$-competitive guarantee of Theorem~\ref{th:end} by following the prediction until it ceases to be tight. At request $r_t$, the algorithm compares $q_t$ with the minimum cost $w_t(P_t)$ of reaching the same configuration after serving the prefix. If $q_t>w_t(P_t)$, it serves $r_t$ and all later requests using \WFA{} with the full request history.

\begin{algorithm}[!htb]
\caption{An exactly consistent $(2k-1)$-competitive algorithm}\label{alg:exact}
\begin{algorithmic}[1]
\FOR{each request $r_t$ and predicted index $i_t$}
  \STATE Update the predicted configuration $P_t$, its cost $q_t$, and the work function $w_t$.
  \IF{$q_t=w_t(P_t)$}
    \STATE Copy the predicted move.
  \ELSE
    \STATE Serve $r_t$ from $C_{t-1}$ using \WFA{} with $w_t$.
  \ENDIF
\ENDFOR
\end{algorithmic}
\end{algorithm}

\begin{proof}[Analysis of Algorithm~\ref{alg:exact}]
A cheapest path to $P_{t-1}$ can take the next predicted move. Hence
\[
 w_t(P_t)\le w_{t-1}(P_{t-1})+q_t-q_{t-1}.
\]
The gap $q_t-w_t(P_t)$ is therefore nondecreasing. Once it becomes positive, the algorithm stays with \WFA{}. On a perfect prediction the gap ends at zero, so the algorithm copies every move and pays $\OPT$.

Let $s$ be the last time in $\{0,\ldots,T\}$ at which $q_s=w_s(P_s)$. The algorithm has paid $q_s$ and is at $C_s=P_s$. Let $Z$ be the final configuration of an offline optimum. Using $w_T(C_T)\ge\OPT$ and $\mathcal S_s\ge2\OPT_s$ in Lemma~\ref{lem:wfa-main} gives
\begin{align*}
 \ALG&\le q_s+w_s(P_s)+\mathcal S_T-\mathcal S_s-w_T(C_T)\\
     &\le k\OPT+2\bigl(w_s(P_s)-\OPT_s\bigr)+\cl(C_0)-\cl(Z).
\end{align*}
Let $\Delta$ be the diameter of the initial sites and the requests through $s$. For $s>0$ the predictor and a free lazy optimum for this prefix share $r_s$. Matching the other $k-1$ servers gives $w_s(P_s)-\OPT_s\le(k-1)\Delta$. The gap is zero for $s=0$.

Take the two walks of the whole-input optimum visiting a diametral pair. If one walk visits both sites, pair it with any other walk. Join their starts and their ends to make a closed route through the pair. Its length is at least $2\Delta$. For either joining edge of length $d'$, the corresponding endpoint configuration has clique weight at least $(k-1)d'$ by the triangle inequality. Consequently
\[
 2(k-1)\Delta\le(k-1)\OPT+\cl(C_0)+\cl(Z).
\]
Substitution gives $\ALG\le(2k-1)\OPT+2\cl(C_0)$.
\end{proof}

\section{Smooth algorithms with repeated switching}\label{sec:overview}
A single prediction error can make Algorithm~\ref{alg:exact} ignore all subsequent advice. To obtain the smoothness guarantees of Theorems~\ref{th:det} and~\ref{th:rand}, we allow the algorithm to leave the predicted path and rejoin it later. Both algorithms use the same switching rule. The deterministic algorithm tracks an auxiliary path, while the randomized algorithm chooses between that path and the prediction.

\subsection{The cost of switching}\label{sec:switch}
At each possible switch we bound the cost of continuing with \WFA{} for the rest of the sequence. The saving relative to $(2k-1)$ times the optimum pays for the extra movement needed to rejoin a reference path.

Choose an initial site $o$ minimizing $g=\sum_{x\in C_0}d(o,x)$. Averaging over the initial servers gives $kg\le2\cl(C_0)$. Adding $g$ to every cost lets us regard each path as starting at $o$ and first moving to $C_0$. We denote charged costs by hats, so
\[
 \cw_t=w_t+g,\qquad m_t=\OPT_t+g,\qquad
 \cq_t=q_t+g,\qquad \cALG_t=\ALG_t+g.
\]
A work table $h$ assigns a value to each configuration and evolves by \eqref{eq:work-exchange}. A continuation with this table runs \WFA{} using $h$ in place of $w$. For the ordinary work table this gives the usual \WFA{} moves. Two other tables let the algorithm restart from a free optimum or from the most distant site visited so far.

\begin{definition}[Saving at a switch]\label{def:saving}
At time $v$, a table $h$ certifies a saving $z$ if running \WFA{} with $h$ from the current state guarantees, for every future request sequence and $t\ge v$,
\begin{equation}\label{eq:price-main}
 \cALG_t\le\min\{(2k-1)m_t,\;km_t+(4k-2)m_v\}-z .
\end{equation}
For several branches with fixed weights, the same definition applies to their weighted mean cost when all branches switch at the same time.
\end{definition}

The first bound preserves the saving even if the sequence ends immediately. The second grows with slope $k$ as the optimum increases. We will combine them to turn a saving proportional to $m_v$ into an improvement proportional to $m_T$.

Write $\langle\cdot\rangle$ for a weighted mean over branches. On each branch let $C_t$ be the current state and $V_t$ a historical configuration covering $r_t$. Define
\[
 H_t(V_t)=km_t-\cw_t(V_t),\qquad H_t=\langle H_t(V_t)\rangle.
\]
The work deficit $H_t(V_t)$ is nonnegative by Lemma~\ref{lem:historical}.

\begin{lemma}[Cost of switching to \WFA]\label{lem:switch}
Let $p_t$ be the largest distance from $o$ to a historical site, $\Delta_t$ the historical diameter and $\mathcal P_t$ the largest perimeter of a triangle of historical sites, allowing repetitions. Put $u_t=m_t-p_t$, $e_t=m_t-\Delta_t$, and
\[
 S_w=2m_t+(k-1)\mathcal P_t-2\langle\cw_t(V_t)\rangle,\qquad
 S_t=\max\{S_w,\ H_t+(k-1)e_t-(2k-1)S_w,\ 2H_t-(k+4)u_t\}.
\]
Then $S_t\ge H_t/9$. Selecting the table for the maximizing term certifies a mean saving of at least
\begin{equation}\label{eq:transfer-main}
 S_t-\big\langle\cALG_t+D(C_t,V_t)-\cw_t(V_t)\big\rangle .
\end{equation}
\end{lemma}

The three scores correspond to full work, a table based at a free optimum, and a table based at the farthest site. The loss in \eqref{eq:transfer-main} is the excess over the cheapest path to the reference. See Appendix~\ref{sec:work} for the proof.

\subsection{An auxiliary path that preserves a saving}\label{sec:tolerant-reference}
If the predictor sends all $k$ servers to a distant cluster, its endpoint may cost nearly $km_t$ to reach, leaving almost no work deficit. Our auxiliary path $\Aux$ tries to serve the cluster with a single server while keeping the cost of rejoining the prediction small.

Fix $0\le\delta\le1/4096$. The auxiliary path starts at $C_0$. With $\caux_i$ denoting its charged cost, put
\[
 E^{\rm aux}_i=\caux_i+D(\Aux_i,P_i)-\cq_i,\qquad
 b_i=2\delta q_i/(3k),\qquad v(x)=d(o,x).
\]
With two servers the algorithm tries the nearest move whenever the resulting excess fits the budget $b_i$. For $k\ge3$, it can open a group consisting of one auxiliary server (the representative), one predicted server (the anchor), and a fixed radius $b$. Initially no group is open.

\begin{algorithm}[!htb]
\caption{Auxiliary reference at budget $\delta$}\label{alg:reference}
\begin{algorithmic}[1]
\FOR{each request $r_i$}
 \STATE Update the prediction and work function. Compute $b_i$ and $u_i$
 \IF{$k=2$}
  \STATE Try a nearest server. If its proposed $E^{\rm aux}$ exceeds $b_i$, project to $P_i$ instead
 \ELSE
  \STATE Drop any group if $8u_i>b$ or a predicted move crosses from radius $>b$ to radius $\le b$
  \IF{a group survives}
   \IF{$v(r_i)>b$}
    \STATE Serve with the representative
   \ELSE
    \STATE Freeze the representative and project the others to $P_i$ with the anchor removed
   \ENDIF
  \ELSE
   \STATE Project to $P_i$
   \IF{$0<b_i\le v(r_i)/2$ and $16u_i\le b_i$}
    \STATE Open a group with threshold $b_i$, using the serving labels of $\Aux$ and $P$
   \ENDIF
  \ENDIF
 \ENDIF
\ENDFOR
\end{algorithmic}
\end{algorithm}
The anchor stays above radius $b$ while the group survives. Removing it from $P_i$ therefore leaves every request of radius at most $b$ covered at its arrival. A serving label may be chosen on a hit
without moving it. The representative's prescribed moves are charged
even if another auxiliary label already occupies the requested site.

Use the prediction $P$ and $\Aux$ as references with weights $1-\pi$ and $\pi$. The deterministic algorithm takes $\pi=1$. The randomized algorithm takes $\pi=\delta$ and samples a branch once before service. It simulates both branches on a common schedule determined by their weighted costs. Only the selected branch moves the physical servers.

Let $q_{V,t}$ be the cumulative cost of the reference $V$ on a branch and $\cq_{V,t}=q_{V,t}+g$. Write
\[
 \detour_t=q_t-w_t(P_t),\qquad \beta_t=2\pi\delta q_t/k .
\]
By the single-switch argument in Section~\ref{sec:mainendpoint}, $\detour_t$ is nondecreasing. Thus $\detour_t\le\detour_T\le\fin$.

\begin{lemma}[Reference cost and saving]\label{lem:reference}
Suppress the time index and write $H=\langle km-\cw(V)\rangle$.
Put $\mathcal B=2\detour+\beta$.
For some absolute $a>0$, at every prefix
\begin{align}
 \langle\cq_V+D(V,P)\rangle&\le\cq+\detour+\beta,
 \label{eq:reference-price}\\
 \langle\cq_V-\cw(V)\rangle&\le\mathcal B,\qquad
 H+\mathcal B+g\ge ak\delta m .
 \label{eq:reference-gain}
\end{align}
\end{lemma}

The first inequality pays for following a reference and then joining $P$. The second line ensures a work deficit whenever the other terms are small. The key distinction is that the surcharge $\beta$ scales with $\pi$, while the guaranteed term $ak\delta m$ does not. Appendix~\ref{sec:reference-analysis} proves these bounds by counting the servers left near $o$ for $k\ge3$ and analyzing the nearest moves separately for $k=2$.

\subsection{Following and rejoining the references}\label{sec:schedule}
Each branch now has a reference path. The algorithm controls the mean cost of returning to these paths,
\begin{equation}\label{eq:excess-main}
 E_t=\langle\ALG_t+D(C_t,V_t)-q_{V,t}\rangle .
\end{equation}
Projection toward $V_t$ cannot increase $E_t$, by \eqref{eq:projection}. By Lemma~\ref{lem:reference}, the loss in \eqref{eq:transfer-main} after projection is at most $E_{t-1}+2\detour_t+\beta_t$. The algorithm uses this test to decide when to follow the references.

When following the reference would leave too little saving, the algorithm serves nearby requests separately. The number of servers needed near $o$ determines the cost of returning to the references. A request $r_i$ is local if $v(r_i)\le2u_i$. The following quantity can be computed using only the requests already seen.

\begin{definition}[Local service allowance]\label{def:allowance}
During a local phase starting at $f$, let $c_{fi}$ be the smallest power of two $h\ge1$ for which $h$ servers starting at $o$ can serve the local requests from $f$ through $i$ for cost at most $18u_i$. For $\sigma_f=[kp_f-\cq_f]_+$, where $[x]_+=\max\{0,x\}$, define
\[
 w^{\rm loc}_{fi}=[c_{fi}p_f/256-p_f-\sigma_f-u_i]_+,\qquad
 \mathcal A_i=\max\{2\detour_i+\beta_i,L_i\}.
\]
Here $L_i$ is the maximum of zero and all charges $w^{\rm loc}_{fj}$ tested through time $i$. A charge is tested on a local arrival in an active phase with a positive pool size cap, before deciding whether to end the phase.
\end{definition}

Algorithm~\ref{alg:tracking} specifies the common schedule. All tests are made before moving any physical server. A transition without service reprocesses the same request with the allowance unchanged.
\begin{algorithm}[!htb]
\caption{Tracking the references with a common switching schedule}\label{alg:tracking}
\begin{algorithmic}[1]
\STATE Choose the auxiliary branch with probability $\pi$ and the prediction branch otherwise.
\STATE Initialize both simulated configurations at $C_0$, with full work in mode \emph{Copy}.
\FOR{each request $r_i$ and predicted index}
 \STATE Update $P_i$, advance Algorithm~\ref{alg:reference}, and compute $S_i$ and $\mathcal A_i$.
 \REPEAT
  \IF{in \emph{Copy}}
   \STATE Serve for free if $p_i=0$.
   \STATE Otherwise, if $S_i\ge2(E_{i-1}+2\mathcal A_i)$, project to the references and keep the maximizing table. If the test fails, enter \emph{Local service}.
  \ELSIF{in \emph{Local service}}
   \STATE Project and resume \emph{Copy} if the return test passes. Otherwise serve with the local pool or the reserved server. On overflow, enter \emph{Waiting}.
  \ELSIF{in \emph{Waiting}}
   \STATE Resume \emph{Copy} if the exit test passes. Otherwise propose a \WFA{} move on each branch. If the mean excess fits the limit, accept the moves. If it exceeds the limit, project and enter \emph{Recovery}.
  \ELSE
   \STATE Resume \emph{Copy} if the return cost is affordable. Otherwise project and update the table selection.
  \ENDIF
 \UNTIL{both branches have served $r_i$}
 \STATE Execute the move of the branch chosen at initialization.
\ENDFOR
\end{algorithmic}
\end{algorithm}

In \emph{Copy}, the test retains at least half the saving in Lemma~\ref{lem:switch}. A local phase starting at $f$ reserves a farthest server for nonlocal requests. On local arrivals the algorithm uses \WFA{} with the largest pool size $c_{fj}$ seen so far in this phase. When the pool grows, its work function restarts with sources at $o$ while the physical servers stay in place. The phase returns by projection if $ku_i\ge K_R(E_{f-1}+2\mathcal A_f+2\mathcal A_i)$ for an absolute constant $K_R$. The pool overflows if its size would exceed a fixed fraction of $k$. A zero cap skips the pool.

In \emph{Waiting}, an ordinary wait limits the proposed mean excess to a constant multiple of $\mathcal A_i$. A zero-cap phase with sufficiently large historical radius instead serves its first request with the entering \WFA{} and uses a limit fixed at entry. In \emph{Recovery}, the algorithm projects until the mean excess falls below a constant multiple of the current allowance. The exact thresholds, exit tests and table choices appear in Appendix~\ref{sec:rules} and the preceding subsection. All of them use only the revealed prefix.

\begin{lemma}[Cost of tracking and rejoining]\label{lem:tracking-main}
For absolute constants $K_1>0$ and $0<\alpha\le1$, the shared schedule serves each request after a bounded number of transitions. At every prefix $t$,
\[
 L_t\le\pre,\qquad E_t\le K_1\mathcal A_t .
\]
At every terminal prefix $T$, there is a common $v\le T$ at which the branches have a mean saving of at least $\alpha k\delta m_v-g$. From $v$ through $T$ they use the corresponding \WFA{} continuation, with an empty continuation allowed when $v=T$.
\end{lemma}

The local service bound in Appendix~\ref{app:cover} uses one optimum attaining $\pre$ to bound each tested charge. Taking their maximum pays for all phases with a single error term. For the saving, Lemmas~\ref{lem:switch} and~\ref{lem:reference} give $ak\delta m_t\le9S_t+2\detour_t+\beta_t+g$. Appendices~\ref{sec:controller} and~\ref{sec:recovery} prove that local service and recovery preserve a constant fraction of the required saving.

\subsection{Proof of the smooth tradeoffs}\label{sec:closing-main}
\begin{proof}[Proof of Theorems~\ref{th:det} and~\ref{th:rand}]
\emph{Smoothness.}
We bound the weighted cost at $T$ by the reference cost plus the mean excess. From \eqref{eq:excess-main} and Lemmas~\ref{lem:reference} and~\ref{lem:tracking-main},
\begin{align*}
 \langle\ALG_T\rangle
 &\le \langle q_{V,T}\rangle+E_T\\
 &\le q_T+\detour_T+\beta_T+K_1\mathcal A_T\\
 &\le q_T+(1+2K_1)\detour_T+(1+K_1)\beta_T+K_1 L_T .
\end{align*}
Substituting $\beta_T=2\pi\delta q_T/k$ gives, for a sufficiently large absolute $K$,
\begin{equation}\label{eq:refined-main}
 \langle\ALG_T\rangle\le
 (1+K\pi\delta/k)q_T+K(\detour_T+L_T).
\end{equation}
Here $q_T=\OPT+\fin$ and $\detour_T,\fin,L_T\le\pre$. For $K\pi\delta/k\le\min\{\epsilon,1\}$ we obtain
\[
 \langle\ALG_T\rangle
 \le (1+\epsilon)\OPT+(2+2K)\pre .
\]

\emph{Robustness.}
Apply Lemma~\ref{lem:tracking-main} to the common switch at $v$. Definition~\ref{def:saving} gives
\[
 \langle\cALG_T\rangle\le
 \min\{(2k-1)m_T,\,km_T+(4k-2)m_v\}-\alpha k\delta m_v+g .
\]
Give the second term in the minimum weight $\alpha k\delta/(4k-2)$ and the first the remaining weight. The terms in $m_v$ cancel. Since $(k-1)/(4k-2)\ge1/6$,
\[
 \langle\cALG_T\rangle\le(2k-1-\alpha k\delta/6)m_T+g.
\]
Substituting $m_T=\OPT+g$ and subtracting $g$ gives an additive term at most $(2k-1)g\le4\cl(C_0)$.

\emph{Parameter choices.}
The improvement in robustness is proportional to $k\delta$. The consistency loss is at most $K\pi\delta/k$. Choose $K$ large enough that $1/K\le1/4096$.

\emph{Deterministic case.} Set $\pi=1$ and take $\delta=\min\{k\epsilon,1\}/K$. The extra factor $K\delta/k$ is at most $\min\{\epsilon,1/k\}$.

\emph{Randomized case.} Set $\pi=\delta$ and take $\delta=\min\{\sqrt{k\epsilon},1\}/K$. The extra factor is now $K\delta^2/k\le\min\{\epsilon,1/k\}$. Since the input is fixed independently of the branch, the weighted mean is the expected cost.

Thus $c=\alpha/(6K)$, $C=2+2K$ and $B=4$ work for both algorithms. The bound in terms of $\eta$ follows from Proposition~\ref{prop:errors-main}.
\end{proof}

The same switching tests also give a guarantee for tight predictions that end at a suboptimal configuration. We record it in Appendix~\ref{app:tight}. All tests and moves can be implemented using $O((t+k)^3)$ arithmetic operations and distance queries per arrival $t$ (Proposition~\ref{prop:implementation}).

\section{Matching lower bounds}\label{sec:limit}
The lower bounds all use the same initial requests on the line. A long continuation in a distant cluster rewards early dispatches, while a return to the origin makes those dispatches expensive. The consistency requirement limits the time an algorithm can spend serving the cluster with too few servers.

\subsection{Exact consistency}
\begin{proof}[Proof of the lower bound in Theorem~\ref{th:end}]
By Lemma~\ref{lem:projection}, we may assume the algorithm is lazy.

For integer $a>2k$ start at zero, put $V=\{a+1,\ldots,a+k\}$ and request $V$ in decreasing order. A sweep visits each site once. Advice dispatches a fresh server to each site, paying $\Sigma=\sum_{v\in V}v=ka+O(k^2)$. Consider a continuation of $a^3$ more sweeps of $V$. For sufficiently large $a$ the prediction is optimal. Reaching $V$ costs at least $\Sigma$ by displacement, and a lazy path never covering $V$ moves at least one unit per sweep.

Exact consistency forces total cost $\Sigma$ almost surely. Equality in displacement precludes any leftward movement, so every request in the initial decreasing sweep requires a fresh server. Keep this first sweep and replace the tail by equally many sweeps of
\[
 U=\{0,1,\ldots,k-2,a+1\}.
\]
The policy must pay at least $(k-1)(a-k)$ more to cover $U$, or pay even more by remaining uncovered. Offline, one server serves the decreasing sweep and remains at $a+1$ while the rest cover the near sites. Its cost is $a+O(k^2)$. Dividing by $a$ and letting $a$ grow proves $r\ge 2k-1$, including any fixed initial allowance.
\end{proof}

\subsection{Relaxed consistency}
\begin{mainthm}[Matching lower bounds]\label{th:limit}
For every $k\ge2$ and $\epsilon\ge0$, the worst-case competitive ratio of any $(1+\epsilon)$-consistent algorithm is at least
\[
 \begin{cases}
  2k-1-C'k\min\{1,k\epsilon\} & \text{for deterministic algorithms},\\[2pt]
  2k-1-C'k\min\{1,\sqrt{k\epsilon}\} & \text{for randomized algorithms},
 \end{cases}
\]
where $C'>0$ is an absolute constant. Both bounds hold on the integer line with a common start and a known horizon.
\end{mainthm}

\begin{proof}
Write $r$ for the robustness ratio. We may assume $r\le2k-1$, since larger ratios already satisfy both bounds. Keep the set $V$ and the initial decreasing sweep from the proof of Theorem~\ref{th:end}.

Continue requesting sites of $V$ while the predicted servers stay still. At any prospective fork let $v$ count the vacant sites of $V$, $W$ the internal movement in $V$, and $\lambda$ the sum of consecutive request distances excluding the trip from zero. Fix the horizon at $k a^4$ requests before any simulation. We use at most $O(a)$ initial requests or sweeps before a long tail, padding its last incomplete sweep with repeats. We let $a$ grow with the problem parameters fixed. The $O(1)$ terms below are uniform over the candidate forks.

If the requests continue cycling through $V$, every lazy path pays at least $ka+W$. A path that covers $V$ makes $k$ dispatches in addition to its internal moves. A path that never covers $V$ moves at least once per sweep for the rest of the horizon. Consistency implies
\begin{equation}\label{eq:budget}
 \EE W\le(1+\epsilon)\Sigma-ka=k\epsilon a+O(1).
\end{equation}
If the sequence turns back to $U$ at the fork, the policy has sent $k-v$ servers out and must bring at least $k-1-v$ back, or spend even more in the tail. Offline, one server follows the far requests and the others cover the near sites, for a total cost at most $a+\lambda+O(1)$. The algorithm pays at least $(2k-1-2v)a+W-O(1)$. Applying robustness and dividing by $a$ gives
\begin{equation}\label{eq:fork-main}
 2k-1-r\le 2\EE v+r\lambda/a-\EE W/a+O(1/a).
\end{equation}

\emph{Deterministic algorithms.} Request a vacancy until $V$ is covered, choosing the site just vacated after every internal move. Each internal move costs at least one. There are at most $k$ fresh dispatches, so \eqref{eq:budget} forces coverage within $k\epsilon a+O(1)$ further requests. This simulation yields a fixed input. At coverage $v=0$ and $\lambda\le W+O(1)$, as only the initial sweep and dispatch transitions remain uncharged. Thus $2k-1-r\le(r-1)k\epsilon$, which gives the stronger estimate
\[
 r\ge1+\frac{2(k-1)}{1+k\epsilon}
   \ge 2k-1-2k\min\{1,k\epsilon\}.
\]

\emph{Randomized algorithms.} For fixed $\theta>0$ take $n=\lfloor\theta a/(k-1)\rfloor$ sweeps of $V$ with alternating directions. At the end of sweep $j$, $\lambda_j=(k-1)j$. Every vacancy was created by a distinct internal move during that sweep. Consequently $\sum_{j\le n}\EE v_j\le\EE W_n$. Averaging \eqref{eq:fork-main} over the $n$ fixed forks and dropping the movement credit, then letting $a$ tend to infinity, gives
\[
 2k-1-r\le 2(k-1)k\epsilon/\theta+r\theta/2 .
\]

Taking the infimum over $\theta>0$ gives $2k-1-r\le2\sqrt{r(k-1)k\epsilon}$. Using $r\le2k-1$ in the square root and $r\ge1$ gives
\[
 r\ge 2k-1-2\sqrt{2}\,k\min\{1,\sqrt{k\epsilon}\}.
\]
Thus $C'=2\sqrt{2}$ suffices for both statements.
\end{proof}

Combining Theorem~\ref{th:limit} with Theorems~\ref{th:det} and~\ref{th:rand} establishes the optimal orders of improvement for both classes of algorithms. Appendix~\ref{sec:sharp} sharpens the randomized estimate by retaining the movement term in \eqref{eq:fork-main}. Appendix~\ref{app:error} adds a second change of demand to prove the lower bounds for the final excess and for direct comparison with the predictor.

\section*{AI Disclosure}
\phantomsection
\addcontentsline{toc}{section}{AI Disclosure}
GPT 6.2 Astra provided the main proofs. The authors revised the exposition for clarity, checked the proofs for correctness, and take full responsibility for the paper.

\phantomsection
\addcontentsline{toc}{section}{References}
\bibliographystyle{abbrvnat}
\bibliography{references}

\clearpage
\appendix

\section{Work-function certificates}\label{sec:work}\label{sec:geometry}
We prove the continuation bound \eqref{eq:price-main} and give three computable lower bounds on its saving. The first uses the full work function. The other two initialize new work functions at a served prefix, one from a free optimum and one from a configuration with a server at the most distant site. A serving row consists of values on configurations that contain the current request and use sites revealed by that time. We suppress time indices when all quantities refer to the same prefix. As in Section~\ref{sec:overview}, angle brackets denote the weighted mean over branches.

\subsection{Geometric estimates}
We use the root and charged costs of Section~\ref{sec:switch}. Write $v(x)=d(o,x)$.

Let $p$ be the largest historical radius, $\Delta$
the historical diameter, $\mathcal P$ the largest historical triangle
perimeter (with repetitions allowed), and set
\[
 u=m-p,\qquad e=m-\Delta,\qquad n=k-2,\qquad
 \mathcal K=\{y,o^\ell\},\quad v(y)=p,\quad \Sigma_X=\sum_{x\in X}v(x).
\]
Every free rooted history connects the historical sites, so $\Delta\le m$.
Doubling its walks gives $\mathcal P\le2m$. Both $u$ and $e$ are
nondecreasing since an increase of the peak or diameter at a new request is at
most the last edge of a free optimal history. These residuals measure the
movement beyond a single radial or diametral traversal.

\begin{lemma}[Work at a historical configuration]\label{lem:historical}
Every historical configuration $X$ satisfies
\begin{equation}\label{eq:visited}
 \Sigma_X\le \cw(X)\le2m+\Sigma_X-2\max_Xv\le km.
\end{equation}
\end{lemma}
\begin{proof}
The lower bound follows from total displacement from $o$.

For a historical configuration $X$, select a largest-radius occurrence.
In a free optimum, reverse the suffix after its visit and route the other endpoints back to the root. These routes cost at most $m-\max_Xv$ beyond the free optimum. Sending the remaining servers from the root costs $\Sigma_X-\max_Xv$, which gives the middle inequality. Finally $\Sigma_X\le k\max_Xv$ and $\max_Xv\le m$.
\end{proof}

For an ensemble of serving configurations $V$, define
$H(V)=km-\cw(V)$, $H=\langle H(V)\rangle$, and $F_V=kp-\Sigma_V$.
Equation~\eqref{eq:visited} implies
\begin{equation}\label{eq:radial-deficit}
 H\ge(1-2/k)(ku+\langle F_V\rangle),\qquad nu\le H.
\end{equation}

\begin{lemma}[Distance to the farthest site and a free optimum]\label{lem:cuts}
For every configuration $X$,
\begin{equation}\label{eq:peak-cut}
 p+D(\mathcal K,X)\le \cw(X)\le p+D(\mathcal K,X)+2u.
\end{equation}

For historical sites $x,z$ and a historical configuration $X$,
\begin{align}
 |v(x)-v(z)|&\le d(x,z)\le |v(x)-v(z)|+2u,\label{eq:radial-metric}\\
 0\le D(\mathcal K,X)-[p+\Sigma_X-2\max_Xv]&\le2u.\label{eq:peak-matching}
\end{align}

For a free serving endpoint $X^\star$ and any $X$ we also have
\begin{equation}\label{eq:diameter-cut}
 m+D(X^\star,X)-2e\le \cw(X)\le m+D(X^\star,X).
\end{equation}
\end{lemma}
\begin{proof}
A cut at the visit to $y$ in any rooted history pays $p$ and leaves a
matching from $\mathcal K$ to its endpoint. For a free endpoint $X^\star$ this gives $D(\mathcal K,X^\star)\le u$. Going through $X^\star$ proves the upper bound in \eqref{eq:peak-cut}.

Only the peak walk of a free optimum can visit radii above $u$. Its length
minus its terminal radius is at most $2u$, and the same bound holds for
each chronological subwalk. For historical sites $x,z$, if either radius is at most $u$, route through
the root. This proves \eqref{eq:radial-metric}. The lower bound in \eqref{eq:peak-matching} follows from the reverse triangle inequality.

For the upper matching bound, send $y$ to a largest-radius occurrence.

At two diametral visits $a,b$, a cut gives
$\cw(X)\ge\Delta+D(\{a,b,o^{k-2}\},X)$. On distinct walks the two
prefixes pay at least $\Delta$. On one walk its middle segment pays
$\Delta$. The later visit keeps the suffix, and the earlier visit returns
along its prefix and takes a spare rooted walk. Testing at a free serving
endpoint $X^\star$ moves the cut configuration to $X^\star$ for at most $e$. The triangle inequality now gives \eqref{eq:diameter-cut}.
\end{proof}

\begin{lemma}[Perimeter bound]
Let $b=\min_X[\ell\cw(X)+\cl(X)]$. Then
\begin{equation}\label{eq:perimeter}
 b\ge\ell\mathcal P.
\end{equation}
\end{lemma}
\begin{proof}
Mark three visits attaining $\mathcal P$ in a history of cost $\cw(X)$.
If at most two walks carry them, close those walks through the root and
their endpoints, choosing a spare if necessary. The closing edge is at
most $\cl(X)/\ell$, by the triangle inequalities through all other
endpoints. For three carrying walks, attach the metric tripod of their
terminal sites. It preserves their pair distances, so creates no shortcut
between old sites. Its legs total their semiperimeter, at most
$\cl(X)/\ell$ since every other endpoint contributes at least that
semiperimeter in distances to the three. For each marked pair average
the routes through the root and through the tripod hub. Their sum is
the extended length of the carrying walks. Either construction gives $\mathcal P\le\cw(X)+\cl(X)/\ell$. Minimizing over $X$ proves the claim.
\end{proof}

\subsection{A common work-function potential}
All selected tables advance by the serving-envelope recurrence
\eqref{eq:work-exchange}. Full work starts with $Q_0=2g$.

\begin{definition}[Cone and inward work tables]\label{def:tables}
At a served prefix $s$, choose a historical configuration $A$ that covers $r_s$. The \emph{cone} with apex $A$ has the row
$h_s(X)=a+D(A,X)$, $X\ni r_s$, where
\begin{equation}\label{eq:cone-shift}
 a=\max\{-\Sigma_A,\ m-\ell\Delta,\ m-2e-D(A,X^\star)\},\qquad
 Q_s=(k+1)a-\cl(A).
\end{equation}

The inward table is defined by
\begin{equation}\label{eq:inward-row}
 a=p-u,\qquad h_s(X)=\max\{\Sigma_X,a+D(\mathcal K,X)\}\quad(X\ni r_s),
 \qquad Q_s=2a.
\end{equation}
Extend each new row by minimizing its value at a historical serving
configuration plus the matching distance to the queried terminal.
\end{definition}

The three terms defining the cone shift give rows that lie below $\cw$ by rooted displacement,
$D(A,X)\le\ell\Delta$ on the serving row, and
\eqref{eq:diameter-cut}, respectively. The cone width $\theta$, defined by
$h\le \cw\le h+\theta$, is at most
$\min\{2\ell\Delta,2e+2D(A,X^\star)\}$.

Both domination and the width bound then hold on arbitrary sites
and persist under the common recurrence. Indeed, from each historical
support $Y$, an update with request $r$ generates candidates $Y-y+r$
with cost $h(Y)+d(y,r)$ for $y\in Y$. Their envelope gives the next
table by matching the requested occurrence.

\begin{lemma}[Joint work-function bound]\label{lem:joint}
For any of these tables put
\begin{align*}
 G_i&=\min_{X,Z}[h_i(X)+h_i(Z)-D(X,Z)],&
 \xi_i&=\max_X[h_i(X)-h_{i-1}(X)],\\
 Q_i-Q_{i-1}&=\max\{\xi_i,G_i-G_{i-1}\},& \Omega_i&=Q_i-G_i.
\end{align*}
Then $\Omega$ is nondecreasing,
$Q_i-Q_j\ge2(\min h_i-\min h_j)$, and a WFA continuation of movement
$W$ from $j$ to $i$ satisfies
\begin{equation}\label{eq:joint}
 \Omega_i\le\ell h_i(Z)-\cl(Z),\qquad
 W+D(C_i,Z)\le h_j(C_j)-Q_j+kh_i(Z)-\cl(Z).
\end{equation}
\end{lemma}
\begin{proof}
Appendix~\ref{sec:determinant} constructs a potential \(\Psi\) with
\(\Delta\Psi\ge\max\{\xi,\Delta G\}\) and
\(\Psi\le G+\ell h(Z)-\cl(Z)\), and verifies \(Q\le\Psi\) for
each source row above. Thus the first inequality of \eqref{eq:joint} holds.
Historical support realizes $G$ and $\xi$. Replace each terminal by a
tight historical support for its work (old work for $\xi$) and apply
Lipschitzness. Thus $Q_i$ is unchanged by finite extensions of the
site set. Equation~\eqref{eq:wfa} gives
$W+h_i(C_i)\le h_j(C_j)+Q_i-Q_j$. Starting at a free minimizer of
$h_j$, both movement and the increase in terminal work are at least
$\min h_i-\min h_j$. For a general start, test $G_i$ at $(C_i,Z)$
in the terminal ceiling. This proves \eqref{eq:joint}.
\end{proof}

\subsection{Paid savings and continuation bounds}

\begin{definition}[Saving of a work table]\label{def:paid}
For a serving state $(C,\cALG)$ define
\begin{equation}\label{eq:paid-saving}
 B_h=\min_X[(2k-1)\cw(X)-kh(X)+\cl(X)],\quad
 F_h=\cALG+h(C)-Q,\quad z_h=B_h-F_h.
\end{equation}
\end{definition}
\begin{lemma}[Continuation and terminal relocation]\label{lem:relocation}
A \WFA{} continuation using $h$ from time $s$ satisfies \eqref{eq:price-main} with $v=s$ and $z=z_h$. At each served prefix, for every $X$,
\begin{equation}\label{eq:join-certificate}
 \cALG+D(C,X)+z_h\le (2k-1)\cw(X).
\end{equation}
\end{lemma}
\begin{proof}
The minima for $b$ and $B_h$ may be restricted to historical serving
endpoints. Replacing a terminal by its serving support saves $(2k-1)d'$ in
$(2k-1)\cw$ and loses at most $(k+\ell)d'=(2k-1)d'$ elsewhere. Applying the same
cancellation to a predecessor of the next work proves that $B_h$ is
nondecreasing. While WFA runs, $F_h$ cannot increase.

Let a full optimum pass through $X$ at $s$ and end at $Z$ at $t$.
Its suffix cost $m_t-\cw_s(X)$ bounds both
$h_t(Z)-h_s(X)$ and $[\cl(X)-\cl(Z)]/\ell$.
Lemma~\ref{lem:joint} gives $\cALG_t\le (2k-1)m_t-z_h$.
Also $h(X)\ge-\Sigma_X$, initially by \eqref{eq:cone-shift} and
subsequently by matching triangles. At a free serving $X^\star$,
$\Sigma_{X^\star}\le m_s$ and $\cl(X^\star)\le\ell m_s$, so
$F_h\le B_h-z_h\le(4k-2)m_s-z_h$. Testing
\eqref{eq:joint} at the final optimum gives the simultaneous bounds
\begin{equation}\label{eq:two-prices}
 \cALG_t\le\min\{(2k-1)m_t,km_t+(4k-2)m_s\}-z_h.
\end{equation}

Testing the terminal bound of Lemma~\ref{lem:joint} at the current state and $X$ gives \eqref{eq:join-certificate}.
\end{proof}

For a reference $(V,\cq_V)$, write $E=\cALG+D(C,V)-\cq_V$ and
$\detour_V=\cq_V-\cw(V)$. Testing $G$ at $(C,V)$ yields
$E+\detour_V\le F_h+\Omega$. A retained table of width $\theta$ satisfies
\begin{equation}\label{eq:retained-saving}
 z_h\ge\Omega+b-\ell\mathcal P-E-\detour_V-2\theta.
\end{equation}
Indeed $B_h\ge b$ and $\cALG+\cw(C)\le2\cw(V)+E+\detour_V$, while
$G(h)\ge G(\cw)-2\theta\ge2\cw(V)-\ell\mathcal P-2\theta$.
For the last bound, cancel the common request in the two minimizing
serving configurations and $V$, and align their standbys in triangles.
The sum of the perimeters is at most $\ell\mathcal P$.

For a serving cone apex $A$, the shift cancels in the mean of \eqref{eq:paid-saving}, giving
\begin{equation}\label{eq:cone-score}
 z_A=\min_{X\ni r}[(2k-1)\cw(X)-kD(A,X)+\cl(X)-\cl(A)]
       -\langle \cALG+D(C,A)\rangle.
\end{equation}
Transferring a score from synchronized costs $(V,\cw(V))$ to
$(C,\cALG)$ loses at most $\langle \cALG+D(C,V)-\cw(V)\rangle$.

\begin{lemma}[Inward peak certificate]\label{lem:inward}
The table \eqref{eq:inward-row} has width at most $3u$ and saves at least
$(2k-1)p+(k-4)u-\cALG-D(C,\mathcal K)$ for every $k\ge2$.
\end{lemma}
\begin{proof}
Put $D_X=D(\mathcal K,X)$. The row lies between $p+D_X-u$ and $p+D_X$,
so \eqref{eq:peak-cut} proves its width. For $v_* =\max_Xv$, the clique
star gives $\cl(X)\ge kv_* -\Sigma_X$. Together with
$D_X\ge p+\Sigma_X-2v_*$ and $v_*\le p$ this yields
$k\Sigma_X-\cl(X)\le p+(k+1)D_X$.
Combining $\cw(X)\ge p+u,p+D_X$ with weights $k-2,k+1$ gives
$(2k-1)\cw(X)-k\Sigma_X+\cl(X)\ge2\ell p+(k-2)u$.
For the other term of the maximum, use $\cw(X)\ge p+D_X$ and
$\cl(X)\ge\ell p-\ell D_X$ to obtain
$(2k-1)\cw(X)-k(a+D_X)+\cl(X)\ge2\ell p+ku$.
Thus $B_h\ge2\ell p+(k-2)u$. Add $Q=2(p-u)$ and subtract
$\cALG+h(C)\le \cALG+p+D(C,\mathcal K)$.
\end{proof}

\begin{lemma}[Three computable admission scores]\label{lem:scores}
At synchronized costs $(V,\cw(V))$, full work, the free cone at $X^\star$,
and the inward peak row save at least, respectively,
\begin{equation}\label{eq:scores}
 S_w=2m+\ell\mathcal P-2\langle \cw(V)\rangle,\qquad
 H+\ell e-(2k-1)S_w,\qquad 2H-(k+4)u.
\end{equation}
Their maximum $S$ satisfies $S\ge H/9$. All three tables have birth
width at most $3u$.
\end{lemma}
\begin{proof}
Full work has $Q\ge2m$ and $B_w=b\ge\ell\mathcal P$.
At $X^\star$ put $\kappa=\max_{X\ni r}[m+D(X^\star,X)-\cw(X)]$.
Equation~\eqref{eq:diameter-cut} gives $0\le\kappa\le2e$ and
width at most $2e\le2u$. Align the standby matchings from $X^\star$ to
$X$ and from $X$ to $V$ in triangles. The perimeter bound and work
Lipschitzness give
\[
 m+D(X^\star,X)-\cw(X)\le m+\ell\mathcal P-D(X^\star,V)-\cw(V)
 \le2m+\ell\mathcal P-2\cw(V).
\]
Averaging shows $\kappa\le S_w$. Substitute
$\cw(X)\ge m-\kappa+D(X^\star,X)$ in \eqref{eq:cone-score} and use clique
Lipschitzness and $D(X^\star,V)\le\ell\Delta$ to obtain the second score.
Lemma~\ref{lem:inward} and $D(\mathcal K,V)\le \cw(V)-p$ give the third.

As $\mathcal P\ge2\Delta$, $S_w\ge2(H-\ell e)$.
The second score is therefore at least $2H-(2k-1/2)S_w$.
Since $S\ge S_w$, this implies $H\le(k+1/4)S$.
This suffices for $k\le8$. For $k\ge9$, the third score and
$(k-2)u\le H$ give $S\ge (k-8)H/(k-2)\ge H/7$.
\end{proof}

\begin{proof}[Proof of Lemma~\ref{lem:switch}]
Apply Lemma~\ref{lem:scores} to the reference states $(V,\cw(V))$. For the chosen table, the difference in $F_h$ between $(C,\cALG)$ and $(V,\cw(V))$ is at most $\cALG-\cw(V)+D(C,V)$ by the Lipschitz property of $h$. The term $B_h$ is independent of the starting state. Averaging the resulting savings in Lemma~\ref{lem:relocation} gives \eqref{eq:transfer-main} and hence the claimed switch.
\end{proof}

\subsection{Geometry when the work deficit is small}

\begin{lemma}[Concentrated configurations]\label{lem:star}
Let $V$ range over serving historical configurations, $H=\langle H(V)\rangle$,
and $X^\star$ be a free optimum serving $r$. For every branch,
$\ell e\le H(V)$ and $\max_{y\in V}d(r,y)\le H(V)$.
Any two free standbys, even from different optima, are within $2H$.
If $H\le m/100$ and $m>0$, some $c\in X^\star-r$ satisfies, for
$\varphi=d(c,\cdot)$,
\begin{equation}\label{eq:star}
 \varphi(r)\ge m-2e,\quad \sum_{X^\star-r}\varphi\le H,\quad
 \left\langle\sum_{y\in V}d(y,r)\right\rangle\le4H,\quad
 (k-2)v(c)\le H .
\end{equation}
Every historical $x$ satisfies $d(x,r)+\varphi(x)\le\varphi(r)+4e$.
\end{lemma}
\begin{proof}
Take a free lazy history to $X^\star$. Since
$\cw(V)\le m+D(X^\star,V)$, cancelling $r$ gives, for every
bijection $\pi:X^\star-r\to V-r$,
\[
 \sum_z (m-d(z,\pi z))\le H(V).
\]
Each summand is at least $e$. In particular $d(z,y)\ge m-H(V)$
for every standby pair. For $y\in V-r$ choose a standby walk that,
together with the serving walk, visited $y$ (any standby if the serving
walk visited it). The two rooted walks give $d(r,y)+d(y,z)\le m$,
so $d(r,y)\le H(V)$. Two free standbys both lie at distance at least
$m-H(V)$ from $y$. The historical perimeter bound $\mathcal P\le2m$
and averaging give their claimed separation.

Now assume $H\le m/100$. The diameter cut matches the two witnesses
to two free occurrences for total distance at most $e$. Their separation
is at least $m-2e>2H$, so one is $r$. Call the other $c$.
The perimeter bound gives $d(x,r)+\varphi(x)\le m+2e\le\varphi(r)+4e$.

Let $L$ be the length of the rooted serving walk and $L_z$ the other
lengths. For $k\ge3$, averaging
$d(z,r)\ge d(z,y)-d(y,r)\ge m-2H(V)$ gives
$L_z+L\ge m-2H$. Summing yields $(k-2)(m-L)\le2\ell H$, so
$L\ge m-4H>m/2$. Thus every historical radius is at most $L$.
Summing $d(z,\pi z)\le L_z+L$ in the first display sharpens the
bound to $(k-2)(m-L)\le H$. This also holds trivially for $k=2$.
Consequently $(k-2)v(c)$ and $\sum_{X^\star-r}\varphi$ are each at
most $(k-2)(m-L)$, since any two standbys are joined via their rooted
walks. Finally $d(r,\pi z)\le m+2e-d(z,\pi z)+\varphi(z)$.
Sum and average to obtain $H+2\ell e+H\le4H$.
\end{proof}

\section{Generalized work-function potential}\label{sec:determinant}
We extend the finite construction of \citet[Theorem~2.4]{ckz} to
1-Lipschitz assignment sources. This extension permits the signed
cone shifts and inward rows used in Section~\ref{sec:work}.
Let $f_1,\ldots,f_k$ be the source rows and initialize work $h$ by
$h_0(X)=\min_\pi\sum_jf_j(x_{\pi(j)})$.
Ordinary uncharged work from $A=\{a_1,\ldots,a_k\}$ has
$f_j(x)=d(a_j,x)$. Give each site $k$ distinct labels at distance
zero, so configurations are represented by distinct columns.

Work over the field of fractions of finite formal sums in $z$, with
real exponents and generic rational-function coefficients. Its
least-exponent valuation satisfies
$\nu(ab)=\nu(a)+\nu(b)$ and
$\nu(a+b)\ge\min\{\nu(a),\nu(b)\}$.
Set $u_x[j]=\gamma_{jx}z^{f_j(x)}$ with independent generic
coefficients. Distinct assignment monomials cannot cancel, so
$\nu\det(u_x:x\in X)=h_0(X)$.
For a request designate one label $r$. Extend $u_r$ to a basis,
scaling a different column to give determinant one. Its inverse sends
$u_r$ to $e_1$. Replace only the first entries by fresh generic
$\delta_x$ of valuation $d(r,x)$, keeping $\delta_r=1$.
A determinant containing $r$ is unchanged. Every other determinant
expands to \eqref{eq:work-exchange}, without cancellation between
fresh coefficients. This proves inductively
$h(X)=\nu\det(u_x:x\in X)$, including repeated physical sites.

Write $\mu(B)$ for the minimum full-minor valuation of a finite
column family and $\mathcal O=\{a:\nu(a)\ge0\}$.
A minimizing basis spans every column over $\mathcal O$, by
Cramer's rule. If $\pi$ deletes the first row, eliminate using a
minimizing projected basis. Expanding full minors and completing a
minimizing projected minor with a least residual $se_1$ shows that
its valuation is
\[
 a_B=\mu(B)-\mu(\pi B).
\]
It is also the least valuation on the first axis in the column
$\mathcal O$-span. Restricting to a spanning subfamily cannot decrease this valuation. The same argument justifies triangular
elimination in any fixed row order.

\begin{definition}[Symmetric-square potential]
Define the symmetric-square potential
\[
 \Psi=\mu\bigl((z^{-d(x,y)}u_xu_y)_{x\le y}\bigr).
\]
\end{definition}

A coordinate change $B$ changes $\Psi$ by $(k+1)\nu\det B$,
since its symmetric-square determinant is $(\det B)^{k+1}$,
as checked on diagonal and elementary matrices. For distance sources,
the triangle inequality bounds quadratic row $(j,l)$ below by
$-d(a_j,a_l)$, so initially $\Psi\ge-\cl(A)$.

\begin{lemma}[Potential increments and terminal bound]\label{lem:potential}
At each update, $\Delta\Psi\ge\max\{\xi,\Delta G\}$. For any terminal configuration $Z$, $\Psi\le G+(k-1)h(Z)-\cl(Z)$.
\end{lemma}
\begin{proof}
In request coordinates put $b_x=\pi u_x$ and
\[
 H=(z^{-d(r,x)}u_x)_x,\quad \bar H=\pi H,\quad
 \bar Q=(z^{-d(x,y)}b_xb_y)_{x\le y},\quad
 C=\mu(\bar H)+\mu(\bar Q).
\]
After updating, each quadratic column lies in the integral span
of the three blocks $e_1^2,e_1\bar H,\bar Q$.
The first and middle coefficients are integral because
$d(r,x)+d(r,y)\ge d(x,y)$. Therefore $\Psi_{\rm new}\ge C$.
If $se_1^2$ lies in the old quadratic integral span, complete it
first by products $z^{-d(r,x)}u_ru_x$ lifting a minimizing
$e_1\bar H$ basis, then by old products lifting a minimizing
$\bar Q$ basis. The triangular block determinant has valuation
$\nu(s)+C$, so $\Psi_{\rm old}\le\nu(s)+C$.
The first-axis residual of $H$, multiplied by $u_r=e_1$, supplies
$\nu(s)=a_H$. Generic first-row expansion gives
\[
 h_{\rm new}(X)-h_{\rm old}(X)
 =\mu(\pi H_X)-\nu\det H_X\le-a_H.
\]
Thus $\xi\le-a_H\le\Delta\Psi$.

An optimal matching admits a 1-Lipschitz $f$ satisfying
$f(x_i)-f(y_i)=d(x_i,y_i)$. To construct it, add edges
$x_i\to y_i$ of weight $-d(x_i,y_i)$ to the metric digraph on
separate occurrences. A negative cycle would improve the matching
by cyclic reassignment. Shortest distances from a zero-cost source
therefore supply $f$.
For a minimizing $G$-pair choose its sign so that
\[
 \mu(D_+)+\mu(D_-)=G,\qquad D_\pm=(z^{\pm f(x)}u_x)_x.
\]
Indeed every pair's sum is at least its work sum minus matching
distance, and the chosen matching witness attains equality.
Normalize $f(r)=0$. Updated first entries are integral and include
$e_1$, so both new full minima equal their projected minima.
If $a_+,a_-$ are the old residual valuations, their new sum is
$G-a_+-a_-\ge G_{\rm new}$.
Every cross product lies in the old quadratic integral span because
$d(x,y)+f(x)-f(y)\ge0$. Their residual product has valuation
$a_++a_-$. The preceding block completion then gives
$\Delta\Psi\ge-a_+-a_-\ge\Delta G$.

Choose the current matching witness and use coordinates of a terminal
$Z$-basis. Triangularize $D_+,D_-$ in the same row order.
Products of corresponding pivots give a triangular minor on square
rows of valuation $G-2h(Z)$. Complete it by off-diagonal columns
$z^{-d(z_j,z_l)}e_je_l$ and undo the coordinate change to obtain
\[
 \Psi\le G+(k-1)h(Z)-\cl(Z).
\]
Together with $\Delta\Psi\ge\max\{\xi,\Delta G\}$, this proves
the potential assertions used in Lemma~\ref{lem:joint}.
Testing $G$ at $(Z,Z)$ gives $G\le2h(Z)$, hence
$\Psi\le(k+1)h(Z)-\cl(Z)$.
For ordinary work, summing extended costs from the initial lower
bound $-\cl(C_0)$ yields \eqref{eq:ec}.
\end{proof}
\begin{lemma}[Initialization]\label{lem:psi-initial}
For each of the three tables in Appendix~\ref{sec:work}, $Q_s\le\Psi_s$ at its initialization time $s$.
\end{lemma}
\begin{proof}
Distance sources at $A$ initially give
$\Psi\ge-\cl(A)$. Adding $a$ to one source adds $(k+1)a$ to $\Psi$.
For full work $(k+1)g-\cl(C_0)\ge2g$ since $\cl(C_0)\le\ell g$.
For \eqref{eq:inward-row}, take one source
$s(x)=\max\{v(x),a+d(y,x)\}$ and $\ell$ copies of $v$.
The minimum assignment is exactly that row. The quadratic $s/s$ row
has valuation at least $2a$ by the triangle through $y$. All other
quadratic rows have valuation at least zero by the root. Thus $\Psi\ge2a$.

For a birth set $S$ of historical sites extend each source $f_j$ by
$\bar f_j(x)=\min_{z\in S}(f_j(z)+d(z,x))$. The same quadratic
bounds hold by triangle inequalities. For a terminal containing the
birth request $r$, its $r$-slot can choose $z=r$ by Lipschitzness.
The assignment value there is therefore the minimum of
$h_s(Y)+D(Y,X)$ over historical $Y\ni r$. Conditioning on $r$
extends this envelope to all terminals without decreasing $\Psi$.
Hence $Q\le\Psi$ at birth.
\end{proof}

\section{Analysis of the auxiliary reference}\label{sec:reference-analysis}

We use $E^{\rm aux}$ and $b_i$ from Section~\ref{sec:tolerant-reference}. Write $\mathcal B=2\detour+\beta$ as in Lemma~\ref{lem:reference}.

\subsection{The joining budget}\label{app:groups}

\begin{lemma}[Joining the prediction]\label{lem:join-aux}
At each prefix, Algorithm~\ref{alg:reference} satisfies
\begin{equation}\label{eq:auxiliary-excess}
 E^{\rm aux}_i\le\detour_i+2b_i\le\detour_i+2\delta q_i/k .
\end{equation}
\end{lemma}
\begin{proof}
With two servers, $E^{\rm aux}_i\le b_i$ by induction since projection never
increases $E^{\rm aux}$. For $k\ge3$ we bound the increase group by group.
Write $D_0=\cq-\Sigma_P$. This quantity is nondecreasing, and
\eqref{eq:visited} gives
\[
 0\le D_0-\detour\le2(m-\max_P v)\le 2u+2F_P/k .
\]

Consider a group from its opening at $s$ through a surviving step $i$.
Here $v(r_s)\ge2b$ and $8u_i\le b$. All visits of radius above $u_i$
lie on the free peak walk through $i$. On any chronological subwalk
the distance traveled exceeds the net radius increase by at most $2u_i$.
Thus after $s$ any low request has radius at most $u_i$, since
otherwise the peak walk drops from $2b$ or more to $b$ or less.
The latest high site $z$ (possibly $r_s$) has $p_i-v(z)\le u_i$,
since any drop from the peak costs at least the size of that drop.

Remove the representative and anchor, matched for free at $s$.
Movement plus matching distance
minus raw movement for the remaining labels never increases, by projection
on low requests and the triangle inequality on high ones. Let $y$ be the
current anchor site. The raw label that served $z$ still sits there.
If it differs from the anchor, match it to the representative at $z$
and redirect its old auxiliary partner $x$ to $y$. The extra cost satisfies
\[
 d(x,y)-d(x,z)\le v(y)-v(z)+2u_i .
\]
For $v(x)\le u_i$ route via the root. Otherwise $x$ was present at
opening and precedes both $y$ and $z$ on the peak walk. The bound also
covers zero extra cost when the serving label is the anchor.
The representative spends at most $v(z)-v(r_s)+2u_i$ and the anchor
at least $v(y)-v(r_s)$. Hence $E^{\rm aux}_i-E^{\rm aux}_s\le4u_i\le b/2$.

If a downward crossing closes the group while $8u\le b$, the increase
in $D_0$ is at least $2(b-u)$, covering this cost. For closures with
$8u>b$, the next opening needs $b_{\rm new}\ge16u>2b$.
Their costs therefore sum to at most $b_i$ through time $i$.
At a surviving step, $E^{\rm aux}_i\le D_0+b_i+4u_i$, with $D_0$ evaluated there.
Since $z\in P_i$, $D_0-\detour_i\le4u_i$ and $8u_i\le b_i$.
Between groups projection cannot increase $E^{\rm aux}$, and the right side of \eqref{eq:auxiliary-excess} is nondecreasing. This proves the claim.
\end{proof}

\subsection{Parking away from the peak for three or more servers}\label{app:parking}

\begin{lemma}[Saving with at least three servers]\label{lem:park-many}
For $k\ge3$, $H+\mathcal B+g\ge 2^{-18}k\delta m$.
\end{lemma}
\begin{proof}
Fix a terminal prefix $t$, suppress its index, and assume $k\ge3$.
Put $X=ku+\langle F_V\rangle+\mathcal B+g$.
In randomized mode $F_P\le2X$ by the raw weight. In deterministic mode the
same bound follows from
$2\Sigma_{\Aux}-\Sigma_P\le\caux+D(\Aux,P)$ and
\eqref{eq:auxiliary-excess}, which give
$(1-1/k)F_P\le F_{\Aux}+u+\detour+\delta q/k\le X$.
Thus $D_0\le3X$ and $|q-km|\le3X$ by $q=kp-F_P+D_0-g$.

Suppose $X<2^{-16}k\delta m$. Then $p\ge m/2$ and $km/2\le q\le 2km$.
Let $f$ be the first time $q_f\ge q/256$. By \eqref{eq:auxiliary-excess},
$\caux_{f-1}\le km/64$, so at most $k/8$ auxiliary servers then
lie above radius $p/4$. For every $i\ge f$,
\[
 16u_i<\delta m/1024<b_i<p/8 .
\]
Every request above $p/4$ outside a group now opens one. Within a group
only the representative can newly exceed $p/4$. Each group opened from
$f$ onward survives the residual test, so closing it consumes more
than $\delta m/1024$ of $D_0$. There are at most $1024D_0/(\delta m)<k/8$
such closures. Allowing one inherited group and one further group, at
most $2+k/4$ servers end above $p/4$. At least $k/12$ therefore remain
below or at $p/4$, even for $k=3$. This gives
$X\ge\delta F_{\Aux}\ge\delta kp/16$, a contradiction. By
\eqref{eq:radial-deficit},
\begin{equation}\label{eq:parking-gain}
 H+\mathcal B+g\ge X/3\ge 2^{-18}k\delta m .
\end{equation}
\end{proof}

\subsection{Two servers on a single arc}\label{app:arc}

\begin{lemma}[Saving with two servers]\label{lem:park-two}
For $k=2$, $H+\mathcal B+g\ge 2^{-18}k\delta m$.
\end{lemma}
\begin{proof}
Deterministically $\mathcal B+g\ge\delta q+g\ge\delta m$. In randomized
mode put $H_P=2m-\cw(P)$. Since the raw weight is at least $1/2$,
it remains to treat $H_P+\detour+g<\delta m/128$.

Fix a free lazy optimum through the terminal time $t$, assigning
each hit to one covering label. Concatenate its two rooted walks,
reversing the standby walk. This gives an arc of length $m$ from the
free standby $c$ to $r_t$. The raw standby is at distance at least
$m-H_P$ from $c$ and at most $H_P$ from $r_t$ by Lemma~\ref{lem:star}
and its proof. Thus $\varphi(r_t)\ge m-2H_P$ for $\varphi=d(c,\cdot)$.
In arclength coordinates $s$ from $c$, $h=s-\varphi$ is nondecreasing
and lies in $[0,2H_P]$.

Let $t_0$ be the last request assigned to the free standby walk,
or zero if none. Both trajectories contain $c$ at $t_0$. Following
its raw label gives $q_t-q_{t_0}\ge m-2H_P$. All subsequent requests
appear in order on the serving arm, after all earlier occurrences.
Tag each label by its last serving occurrence or initial site.
Even on a hit, assign the serving label the new occurrence at zero cost.

\emph{Paying for nearest moves.} We claim that on this suffix the positive increments of $E^{\rm aux}$ from
accepted nearest moves, including one last tentative nearest move,
sum to at most $12H_P$. For auxiliary origin $x$, raw origin $y$
and request $z$, deleting these origins from an old matching costs
at most $d(x,y)$ by reconnecting their partners. Thus
\[
 \Delta E^{\rm aux}\le d(x,z)+d(x,y)-d(y,z).
\]
After the first suffix request the preceding request is available
at coordinate $J\ge\max\{s(x),s(y)\}$. Hence $d(x,z)\le s(z)-J$
and $J-s(x)\le h(z)-h(x)$. Substitution gives
\[
 \Delta E^{\rm aux}\le s(y)-J+|s(x)-s(y)|+h(z)-h(y)
 \le h(z)-h(x)+h(z)-h(y).
\]
These nonnegative increments telescope over the two labels of each
trajectory, even if intervening projected steps are omitted, for a
total of at most $8H_P$.

On the first suffix request, if $y=c$, the matching estimate gives
$\Delta E^{\rm aux}\le h(z)$ by routing through $x$ along the arc. If neither
origin is $c$, both paths leave $c$ fixed and $\Delta E^{\rm aux}\le0$.
Otherwise $x=c$ and the other auxiliary label $x'$ has
$s(x')\le h(z)$ by nearest service. Cancelling the common $c$ before
service gives $\Delta E^{\rm aux}=d(c,z)-d(y,z)+d(x',c)-d(x',y)
\le2d(c,x')\le4H_P$. This proves the claim.

\emph{The last half-trip.} Let $f$ first satisfy $q_f-q_{t_0}\ge m/2$. At every $i\ge f$,
$b_i-b_{t_0}\ge\delta m/6>12H_P$. As $E^{\rm aux}_{t_0}\le b_{t_0}$ and
rejections project, every nearest proposal from $f$ onward passes.

Write $j=f-1$, $Q=\caux_j$ and $M=\max_{\Aux_j}\varphi$.
We have $E^{\rm aux}_j\le b_j\le\delta m$ and
$\cq_{t_0}\le m+H_P+\detour$ by the raw travel bound. Hence
$Q\le(3/2+2\delta)m$. Also $\cq_i-\sum_{P_i}\varphi$ is nondecreasing
and ends at most $2H_P+\detour$. Matching at $j$ gives
\[
 Q=\cq_j-D(\Aux_j,P_j)+E^{\rm aux}_j
 \le\sum_{\Aux_j}\varphi+2H_P+\detour+E^{\rm aux}_j\le2M+2\delta m .
\]
At $f$ a server attaining $M$ could travel along
the arc to the request. Each later nearest fee is at most the distance
from the preceding request. Therefore
\[
 \caux_t\le Q+m-M\le m+Q/2+\delta m\le(7/4+2\delta)m.
\]
The auxiliary deficit is at least $m/8$, with weight $\delta$.
This completes \eqref{eq:reference-gain} for $k=2$.
\end{proof}

\begin{proof}[Proof of Lemma~\ref{lem:reference}]
By Lemma~\ref{lem:join-aux} the mean excess cost of joining $P$ is at most $\pi(\detour+2\delta q/k)\le\detour+\beta$. This proves \eqref{eq:reference-price}. Since $\cw(V)\ge\cw(P)-D(V,P)$, we also have $\langle\cq_V-\cw(V)\rangle\le 2\detour+\beta$. Lemmas~\ref{lem:park-many} and~\ref{lem:park-two} give the remaining inequality of \eqref{eq:reference-gain}.
\end{proof}

\section{Tracking two references on a shared schedule}\label{sec:controller}

This appendix gives the exact tests for the schedule of Section~\ref{sec:schedule} and proves Lemma~\ref{lem:tracking-main}.

The common schedule is deterministic given the two references and their weights. In randomized mode
both branches are simulated, and only the branch sampled before service
is executed. All ties are settled by revelation order and then server
order. Hence the schedule is independent of the sampled branch.

On a branch let $(V,\cq_V)$ be its reference and $(C,\cALG)$ its operating
state. Put
\[
 \beta_t=2\pi\delta q_t/k,\qquad
 \overline{\detour}_t=\langle \cq_{V,t}-\cw_t(V_t)\rangle,\qquad
 E_t=\langle \cALG_t+D(C_t,V_t)-\cq_{V,t}\rangle.
\]
Each projection targets its own reference. It never increases $E$.
Feasibility gives $E\ge-\overline{\detour}$.

Start in Copy with full work and high reserve. On each arrival
advance the prediction and the reference paths. Update the allowance
once before applying the rules below. Both branches simulate every test
and make the same transitions. In deterministic mode only the auxiliary
branch is needed.

\subsection{One active window}\label{app:cover}

Use the local charges and allowance of Definition~\ref{def:allowance}.

Initialize $L_0=\mathcal A_0=j_0=0$. If a positive-cap local phase
starting at $f$ is already active and arrival $i$ is local, put
$L_i=\max\{L_{i-1},w^{\rm loc}_{fi}\}$ even if this arrival ends the phase.
Otherwise keep $L_i=L_{i-1}$. Freeze
\begin{equation}\label{eq:allowance}
 \mathcal A_i=\max\{2\detour_i+\beta_i,L_i\},\qquad
 j_i=2\mathcal A_i,\qquad x_i=E_{i-1}+j_i
\end{equation}
through all tests of the same unserved arrival.
A phase started on this arrival has $c_{ii}=1$ and zero charge.
Thus every proposal used to size the pool is accounted for and
$\mathcal A_i$ is nondecreasing.

\begin{lemma}[Observable local coverage]\label{lem:cover}
Suppose $O$ is a tight lazy path through $i$ and
$q_f-q_f(O)\le\xi$ for some $\xi\ge0$. Then
$c_{fi}p_f\le256(p_f+\sigma_f+\xi+u_i)$.
In particular, on every completion,
\begin{equation}\label{eq:allowance-bound}
 \overline{\detour}_t\le \mathcal A_t\le\max\{2\detour_t+\beta_t,\pre\}\le 2\pre+\beta_t .
\end{equation}
\end{lemma}
\begin{proof}
By tightness $\cw_f(O_f)=g+q_f(O)\ge\cq_f-\xi$.
By \eqref{eq:visited},
\[
 kp_f-\sum_{O_f}v\le kp_f-\cw_f(O_f)+2m_f
 \le \sigma_f+\xi+2p_f+2u_f.
\]

In a free history through $i$, nonpeak walks cost $b\le u_i$ in total.
The peak walk's length exceeds its final radius by at most $2(u_i-b)$.
Its last local visit has radius at most $2u_i$. Shortcutting all walks
to local visits therefore gives a rooted cover of cost at most $4u_i$,
and $c_{fi}\le2k$. If $p_f=0$ the desired inequality is immediate.
If $u_i=0$, all local visits are at the root and $c_{fi}=1$.

Otherwise take $h=128(1+(\sigma_f+\xi+u_i)/p_f)$ and
$\rho=8u_i/h$. Keep the at most $h/2$ free routes reaching beyond
$\rho$. Assign the remaining visits to their walks in $O$. Cut its
peak walk at the peak visit. By \eqref{eq:peak-cut}, the resulting
pieces' length exceeds their endpoint distances by at most $2u_i$,
since those distances sum to at least $p_i+D(\mathcal K_i,O_i)$.
Apart from the two cut pieces, an assigned walk either starts below
$p_f/2$ at $f$, or incurs excess at least $p_f-2\rho$ by visiting
$\rho$ or less later. Their number, including the pieces, is at most
\[
 2+\frac{2(2p_f+2u_f+\sigma_f+\xi)}{p_f}
   +\frac{2u_i}{p_f-2\rho}\le h/2.
\]
Each serves its assigned visits from the root for at most $3\rho$
plus its excess, as first and last assigned radii are at most $\rho$.
The total cost is at most $4u_i+3\rho h/2+2u_i=18u_i$.
Rounding $h$ up to a power of two proves the first claim.
Now take one whole optimum attaining $\pre$ and $\xi=\pre$. Substituting
in \eqref{eq:allowance} bounds its window term by $\pre$.
The other term is $2\detour_t+\beta_t$, with $\detour_t\le\fin\le\pre$.
Lemma~\ref{lem:reference} proves $\overline{\detour}_t\le \mathcal A_t$.
\end{proof}
\subsection{Admission and service rules}
Let $S_i$ and its maximizing table be the scores of
Lemma~\ref{lem:scores}. On a proposed projection, transferring that
table to the operating state loses at most
$x_i=E_{i-1}+j_i\ge j_i/2$. Its paid saving is at least $S_i-x_i$.
At a served state the saving is at least $S-E-\overline{\detour}$.
After decreasing the absolute gain constant of Lemma~\ref{lem:reference},
put $\lambda=ak\delta$, $0<a\le1$, so that
\begin{equation}\label{eq:gain-to-score}
 \lambda m\le S+j/2+g.
\end{equation}
For analysis define $s_t=[\lambda m_t-g]_+/K_*$.
A high or low reserve means a paid certificate of at least
$s_t+\tau nu_t$, with $\tau=\tau_H$ or $\tau_L$.
The constants are fixed in Appendix~\ref{app:invariants}.
An admission pass $S_i\ge2x_i$ pays the high reserve, since
$S_i\ge nu_i/9$ and $j_i/2\le S_i/2$.
A failed admission has $H_f=O(b_0)$, where $b_0=x_f$.
Initially full work has high reserve because its certificate at $C_0$ is
$\ell g+\cl(C_0)\ge kg$.

Maintain one selected table common to the branches and advance it on
every request, including projected requests. A full-work selection uses
the value of $Q$ accumulated since time zero. Tests precede physical movement. An exit without
service reprocesses the same arrival. Lemma~\ref{lem:tracking-invariants} establishes bounded reprocessing.

A local-service phase opens at $f=s+1$, storing $p_f>0$ and $b_0=x_f$.
Its cap is the largest power of two at most $\nu k$, or zero if there
is none, where $\nu=\gamma\tau$ uses the current reserve.
For positive cap, reserve a largest-radius physical server at entrance
in each branch for all requests above $2u_i$. The remaining servers,
in fixed order, form the local pool. At a local arrival propose the
running maximum $h_i=\max_j c_{fj}$ over this phase's local arrivals
through $i$. A pool size exceeding the cap causes overflow before service.
Otherwise use the first $h_i$ local servers. Whenever this dyadic pool size
increases, start a new local WFA with $h_i$ root sources on the new
segment's local subword, keeping the physical servers in place.
A hit in the chosen pool costs zero. Final lazy simulation is allowed.

After positive-cap service on $(s,t]$, overflow selects the inward row
if
\begin{equation}\label{eq:overflow-test}
 2(k-1)(p_t-p_s)+ku_t/2\ge(4k-2)u_s.
\end{equation}
Otherwise it retains the entering table. With zero cap let $B=C_Lkb_0$.
If $p_f\ge W_1B$, the phase serves its entrance by the entering WFA
and starts a long wait. In all other overflow cases start an ordinary
wait on the unserved request.

During an ordinary wait set $D_i=C_Wj_i$ and cap mean excess at $K_0D_i$.
A long wait uses its frozen cap $B$. Upon ordinary rejection freeze
$B=D_i$. For any $X$ put $S_X=\sum_{x\in X}d(x,r)$ at the last served request $r$. Set
\begin{equation}\label{eq:recovery-scores}
 c_U=(2k-1)m-\ell^2\Delta-\langle \cALG+S_C\rangle,\qquad
 Z=\max\{S-E-\overline{\detour},c_U\}.
\end{equation}
If $Z\ge B/100$, select its maximizing table, either an admission
table or the all-current cone at $U=\{r^k\}$.
Otherwise retain the old table after ordinary rejection and choose
the cone at $J_t=\{r_t,o^\ell\}$ after long rejection.
These choices certify each projected prefix. Initialize a fresh table
only on exit from recovery.

\subsection{The four service rules}\label{sec:rules}
Every test uses only the
revealed prefix. A return without service reprocesses the same arrival.

\emph{Copy.} If \(p_i=0\), serve for free. If \(S_i\ge2x_i\), project
to the reference, select the maximizing certificate, and set high reserve.
Otherwise open the local-service phase described above with \(f=i\)
and \(b_0=x_i\).

\emph{Local service.} With positive cap, first test
\(ku_i\ge K_R(b_0+j_i)\). A pass projects, selects the maximizing
certificate, and returns to Copy with high reserve. Otherwise use the
distant server or the proposed local pool if its size fits the cap.
On overflow, apply \eqref{eq:overflow-test}. With zero cap, use the
mandatory entrance and long-wait rule above. All other cases start
ordinary waiting on the unserved arrival.

\emph{Waiting.} An ordinary wait exits to Copy with high reserve if
\(kp_{i-1}>W(D_i+x_i)\), retaining its table. A long wait exits to Copy
with low reserve if \(E_{i-1}\le C_{\rm aff}j_i\), retaining both table
and certified origin. If neither exit applies, form the WFA proposal in
each branch. Accept when mean excess is at most \(K_0D_i\) for an
ordinary wait or \(B\) for a long wait. On rejection, freeze \(B=D_i\)
in the ordinary case, discard the proposals, project on this arrival,
select the certificate prescribed by \eqref{eq:recovery-scores}, and
enter Recovery.

\emph{Recovery.} If \(E_{i-1}>C_{\rm aff}j_i\), project and update
the certificate choice using \eqref{eq:recovery-scores}. Otherwise
initialize the selected certificate if fresh and return to Copy with low
reserve. The selection uses the last served prefix. An increase in the
new arrival's allowance does not change that certificate's birth data.

\subsection{Local service and recovery guarantees}\label{sec:restricted}
Throughout positive-cap service, $\nu k\ge1$. Choose $\nu$ small
enough that $k\ge8$, hence $n\ge k/2$ and $k-4\ge k/2$.
At a failed entrance, \eqref{eq:radial-deficit} gives
$ku_f+\langle F_{V,f}\rangle=O(b_0)$ and
$\langle \cq_{V,f}\rangle\ge kp_f-O(b_0)$.
Write $B_i'=b_0+j_i$.

\begin{lemma}[Cost and saving of a local-service phase]\label{lem:restricted}
Every local proposal after a failed direct-return test satisfies
$h_ip_f\le C_{\rm pool}B_i'$. Every served restricted prefix has
\begin{equation}\label{eq:restricted-excess}
 E_t\le C_E(b_0+j_t+u_t)+C_1hu_t,
\end{equation}
where $h$ is its last executed pool size, zero before local service.
A direct-return pass pays high reserve. Otherwise the retained or
inward certificate pays $s_t+\nu ku_t$, and overflow chooses a
certificate attaining this bound.
\end{lemma}
Lemma~\ref{lem:restricted} uses one radial movement account to control
both the joining cost and the loss of a retained certificate. Its proof
is in Appendix~\ref{app:restricted}. The next two lemmas bound the saving after rejection in each of the two waiting modes.
\begin{lemma}[Certificate after ordinary rejection]\label{lem:ordinary}
Suppose ordinary waiting opens at $e_0$ with mean excess, mean deficit,
and width at most $D_{e_0}$, with width required after the first update.
Freeze $B=D_i>0$ at the first rejected WFA proposal $i$.
For $K_0$ sufficiently large in terms of $W$, at every projected
prefix $t\ge i$ with $\overline{\detour}_t\le B/100$, either the retained table
saves $B$ or $c_U\ge B$.
\end{lemma}
A failed entrance of scale $b_0$ has
$H_f,\overline{\detour}_f,(E_{f-1})_+=O(b_0)$. Serve its request by the
entering WFA and retain that table. Set $B=C_Lkb_0$ and use the
long rule when $p_f\ge W_1B$.

\begin{lemma}[Certificate after long rejection]\label{lem:long}
Serve $f$ and accept WFA steps until an affordable exit or a first
rejected proposal $i$ with mean excess above $B$.
At each projected prefix $t\ge i$ with $\overline{\detour}_t\le B/100$, if
both entries of $Z$ in \eqref{eq:recovery-scores} are below
$T_0=B/100$, then $k\ge3$ and the cone at $J_t=\{r_t,o^\ell\}$
saves $T_0$ with birth width at most $4u_t$. Throughout the wait and
recovery the mean excess stays at most $B$.
\end{lemma}
Appendix~\ref{app:ordinary} uses three marked visits for $k\ge3$ and
a scalar work row for $k=2$. Appendix~\ref{app:long} shows that in
the difficult case a single walk serves the interval between two
concentrated prefixes. This certifies either the all-current or the root cone.

\subsection{The global invariant}
\begin{lemma}[Tracking invariants]\label{lem:tracking-invariants}
There are absolute choices of the algorithm's constants for which every
arrival is served after a bounded number of transitions and
\(E_t\le C_0'j_t\) at every prefix. Every table entering a positive local
pool has propagated width at most \(6u_t\). At any terminal prefix,
either the current state has a certificate of saving at least
\((\lambda m_t-g)/K_*\), or the algorithm has followed one common
certified WFA continuation from a prefix \(v\) whose saving is at least
\((\lambda m_v-g)/K_*\). The origin is common to all branches.
\end{lemma}

Appendix~\ref{app:invariants} proves this invariant by induction on the four rules.
\begin{proof}[Proof of Lemma~\ref{lem:tracking-main}]
Fix an optimum attaining $\pre$ in \eqref{eq:pre-main}. It is tight at every prefix, so Lemma~\ref{lem:cover} with $\xi=\pre$ gives $w_{fi}^{\rm loc}\le\pre$ for every tested charge. Taking the maximum gives $L_t\le\pre$. Since $j_t=2\mathcal A_t$, Lemma~\ref{lem:tracking-invariants} gives $E_t\le2C_0'\mathcal A_t$. Its last conclusion gives a common origin $v$, possibly the current prefix, with mean saving at least $(ak\delta m_v-g)/K_*$. Take $\alpha=a/K_*$, decreasing it if necessary, and use $K_*\ge1$.
\end{proof}

\section{Verifying the tracking invariants}\label{sec:recovery}
\subsection{Cost and saving of local service}\label{app:restricted}
\begin{proof}[Proof of Lemma~\ref{lem:restricted}]
At opening, \eqref{eq:reference-price} gives
$\langle \cq_{V,f}\rangle-\cq_f\le \detour_f+\beta_f\le \mathcal A_f\le b_0$,
so $\sigma_f=O(b_0)$. For a proposal, choose a local arrival $j\le i$
attaining $h_i=c_{fj}$. Its charge was recorded, or it was zero at $j=f$.
By \eqref{eq:allowance} and monotonicity,
\begin{equation}\label{eq:proposal-rank}
 h_ip_f\le256(p_f+\sigma_f+u_j+L_j)=O(p_f+b_0+j_i+u_i).
\end{equation}
At the last local service of any pool size segment, its pool size is at least
$c_{fi}$. Deleting earlier visits from the window's cover bounds
the segment's rooted optimum by $18u_i$.

\emph{One movement account.} Let $h^+=\max\{1,h\}$, let $z$ be the distant server with radius
$\zeta$, and put $\Sigma=\sum_{C-z}v$. For a pool size-$h'$ segment,
WFA and \eqref{eq:ec} bound its movement plus change in $\Sigma$
by $(h'+1)$ times its free rooted optimum. Its initial table is
$\sum_{C'}v$ and terminal work dominates $\sum_{C''}v$.
For one source the extended cost is twice its rooted route length.
Dyadic pool sizes sum to at most $2h$, so
$W_{\rm loc}+\Sigma_t-\Sigma_s\le72hu_t$ and
$W_{\rm loc}\le hp_s+72hu_t$.

For consecutive distant services $j<i$, if $v(r_j)>u_i$, both are on
the free peak walk at $i$ and $d(r_j,r_i)\le m_i-m_j$.
Otherwise $u_i\ge v(r_j)>2u_j$ and $p_j-v(r_j)\le u_j$.
Routing through the root gives
$d(r_j,r_i)\le m_i-m_j+4(u_i-u_j)$.
The first distant move costs at most $p_i-\zeta_s+4u_i$ by
\eqref{eq:radial-metric}, since $p_i-v(r_i)\le u_i$.
Summing gives $W_{\rm far}\le\zeta_t-\zeta_s+6u_t$.
The distant server was largest at entry. Assign the terminal peak to
it using \eqref{eq:radial-metric}. Together these bounds give
\begin{equation}\label{eq:radial-account}
 W+D(C_t,\mathcal K_t)\le D(C_s,\mathcal K_s)+p_t-p_s+80h^+u_t.
\end{equation}

Every table entering a positive pool has propagated width
$\theta\le6u_t$, as proved by the recovery lemmas below.
Equations~\eqref{eq:peak-cut} and \eqref{eq:radial-account} imply
$W+\cw_t(C_t)-\cw_s(C_s)\le2(p_t-p_s)+(80h^++2)u_t$.
Replacing work by the retained table costs $\theta$. Its clock
increases by at least $2(m_t-m_s)-2\theta$, by Lemma~\ref{lem:joint}.
Since $u$ is nondecreasing, the entire deficit bill is
\begin{equation}\label{eq:restricted-deficit}
 \Delta(\cALG+h(C)-Q)\le(80h^++2)u_t+3\theta=O(h^+u_t).
\end{equation}

\emph{Joining the reference.} For reference label $j$ let $M_j,s_j$ be its largest and current
radii. Then
$\sum_j(2M_j-s_j)\le \cq_V\le2m+\sum_js_j-2\max_js_j+\detour_V$
by \eqref{eq:visited}. Sorting and using $\max M_j=p$ gives
$\sum_{j<k}(M_{(j)}-s_{(j)})\le u+\detour_V/2$.
The minimum present radius is therefore at least the entrance minimum
minus $u+\detour_V/2$. At a local arrival, averaging yields
$p_f\le\langle F_{V,f}\rangle+3u_i+\overline{\detour}_i/2$.
Equation~\eqref{eq:proposal-rank} becomes
$h_ip_f=O(b_0+j_i+u_i)$.
A failed direct test has $ku_i<K_RB_i'$. Choosing $\nu K_R\le1$
gives $u_i\le B_i'$, proving the pool size bound even at overflow.

Freeze local servers and let $j$ be the last distant service.
In the initial-to-$V_j$ matching, force $z_s$ to match $r_j$.
For ordered real numbers $a\ge b$, swapping two matches increases
absolute-distance cost by at most $2[a-c]_+$ when $a$ is rematched
to $c$. Here $\zeta_s\le p_s\le v(r_j)+u_j$.
Equation~\eqref{eq:radial-metric} adds at most $4u_j$. Replacing the forced
edge by the distant route costs at most $6u_j$ more. Extending the
matching along references before and after $j$ gives
$E_t\le E_s+12u_t$ with local servers frozen. With no distant
service, simply extend the matching. Restoring local moves costs at
most $2W_{\rm loc}$ in movement and matching distance.
Use the pool size bound at the last local arrival to obtain
\eqref{eq:restricted-excess}, with constants independent of $K_R,\nu$.
At a direct pass, choose $K_R$ large and then $\nu$ small to give
\[
 x_i\le(C_E+1)B_i'+(C_E+C_1)\nu ku_i\le ku_i/80.
\]
Thus $S_i\ge nu_i/9\ge4x_i$, paying high reserve.

\emph{Retained savings.} Entry pays $s_s+\tau nu_s$. Test \eqref{eq:join-certificate} at $\mathcal K_s$
and use \eqref{eq:peak-cut} to bound
$\langle \cALG_s+D(C_s,\mathcal K_s)\rangle\le (2k-1)(p_s+2u_s)-s_s-\tau nu_s$.
By \eqref{eq:restricted-deficit}, \eqref{eq:radial-account}, and
Lemma~\ref{lem:inward}, retained and inward certificates pay the
entry saving plus, respectively,
\[
 -C\nu ku_t,\qquad
 2(k-1)(p_t-p_s)-(4k-2)u_s+(1/2-C\nu)ku_t.
\]
The test \eqref{eq:overflow-test} chooses the larger lower bound.
It dominates their convex combination with inward weight $\tau/16$.
Using $n\ge k/2$, $4k-2\le4k$, $2(k-1)\ge k$, and sufficiently small
$\gamma$ in $\nu=\gamma\tau$, the saving is at least
$s_s+(\tau/16)k(p_t-p_s)+(\tau/4)ku_s+(\tau/64)ku_t$.
Since $s_t-s_s\le k(m_t-m_s)/K_*$, taking $K_*$ last leaves
$s_t+\nu ku_t$. Before first movement the entry certificate suffices.
\end{proof}
\subsection{Ordinary recovery}\label{app:ordinary}

For $U=\{r^k\}$, every serving $X$ satisfies $D(U,X)=S_X\le\ell\Delta$
and $\cl(X)\ge S_X$. Thus \eqref{eq:cone-score} gives $z_U\ge c_U$.
In either recovery, $c_U>0$ implies $\ell\Delta<2m$ by feasibility.
If a positive pool is possible, $\ell\ge7$, so $u\ge m-\Delta\ge2m/3$
and the birth width is at most $2\ell\Delta\le6u$.

\begin{proof}[Proof of Lemma~\ref{lem:ordinary}]
Write $F$ for the branch deficit \eqref{eq:paid-saving} at $i-1$.
The WFA steps give $\langle F\rangle\le B$.
The rejected proposal has mean excess at most $\langle F\rangle+\Omega_i$
by testing $G_i$ at the proposed state and reference. Hence
\begin{equation}\label{eq:rejection-omega}
 \Omega_t\ge\Omega_i>(K_0-1)B,\qquad E_t\le K_0B,
\end{equation}
where the second bound follows by projecting from the preceding accepted state
or the entrance.

\emph{Three or more servers.} Suppose the retained mean saving is below $B$.
By \eqref{eq:retained-saving} and $\theta\le B$,
$A=b_t-\ell\mathcal P_t\le5B$.
Mark three visits attaining $\mathcal P_t$ on a rooted history attaining $b_t$.
For $e_0\le j\le i$ let $R_j$ be the greatest radius of a mark strictly
before $j$ (zero if none). We claim
\begin{equation}\label{eq:three-marks}
 \Omega_j\le 10\ell R_j+3A .
\end{equation}

Choose just three walks containing all marks, adding spares as needed.
Join their endpoints to a common hub $c$ by a metric tripod, whose total
length is at most the final clique divided by $\ell$ as in \eqref{eq:perimeter}.
The three extended walks have total length at most $\mathcal P_t+A/\ell$.
If a mark $x$ is missing after cutting at $j$, then
$d(o,c)\le A/\ell+2v(x)$. Indeed, with three carrying walks, route
the two sides incident to $x$ via $o$ and the opposite side via $c$.
This pays the perimeter using $2v(x)$ and the two other walks, leaving
the walk through $x$ to pay $d(o,c)$. With fewer carriers a spare
walk suffices.

Let $X_j$ be the prefix endpoint and keep the three suffixes, including
the visits at $j$. Their total length with terminal legs is at most
$\mathcal P_t+A/\ell-\cw_j(X_j)$, by subtracting the entire prefix cost
from the budget for all walks. Join their starts by a tripod of length
at most $\cl(X_j)/\ell$. If any marks are missing, append to one suffix
a loop from $c$ to $o$, out and back for each missing mark, then back to $c$.
This costs at most $2A/\ell+10R_j$. The walks again connect two common
ends and contain all marks, so their length pays $\mathcal P_t$ by
the same tour or averaging argument as in \eqref{eq:perimeter}.
Rearranging gives \eqref{eq:three-marks} since
$\Omega_j\le\ell\cw_j(X_j)-\cl(X_j)$.

The failed peak test gives $kp_{e_0-1}\le3WB$ and, after a marked
waiting step $j<i$, $kv(r_j)\le W(3B+\Omega_j)$, since
$E_j\le B+\Omega_j$ and $C_W\ge1$. Put $M_0=3W$,
$M_{s+1}=\max\{M_s,W(18+10M_s)\}$. Applying \eqref{eq:three-marks}
at the marks in order gives $kR_i\le M_3B$, hence
$\Omega_i\le(10M_3+15)B$, contradicting \eqref{eq:rejection-omega}
for $K_0\ge10M_3+16$.

\emph{Two servers.} On one branch let $a$ be the current request ($o$ initially),
$p,y$ the operating and reference standbys, and $\rho=\cALG-\cq_V$.
For the retained table put
\[
 f(x)=h(\{a,x\}),\quad \tau(z)=\min_x(f(x)-d(z,x)),\quad
 M=\max\{d(a,p)-\tau(y),\,d(a,y)-\tau(p)\}.
\]
We show $\rho+M\le F$ throughout projection. At $i-1$,
$\rho+f(p)+f(y)\le F+Q$ since $f(y)\le\cq_V$.
Use $Q=G+\Omega$, $\Omega\le\tau(a)$, $G\le f(y)+\tau(y)$
and $f(p)\ge\tau(a)+d(a,p)$, then interchange $p,y$.

At request $b$ put $d'=d(a,b)$. The serving envelope and triangle
inequality give the exact updates
\[
 f'(x)=\min\{f(x)+d', f(b)+d(a,x)\},\qquad
 \tau'(z)=\min\{\tau(z)+d', f(b)-d(a,z)\}.
\]
One may include $b$ in the old minima by metric extension from old
supports. If both current servers serve, $\rho,p,y$ are unchanged.
Then $d(b,p)-\tau'(y)\le M$ by
$d(b,p)\le d'+d(a,p)$ and $f(b)\ge d(b,p)+\tau(p)$,
and likewise with $p,y$ interchanged.
Otherwise one new standby is $a$. If the other is $z$, then
$M'\le d(a,z)-\tau(a)$ since $\tau'(a)=\tau(a)+d'$ and $\tau'$ is
1-Lipschitz. The new branch excess $\rho'+d(a,z)$ is at most
$F+\Omega_{i-1}\le F+\tau(a)$ by projection and monotonicity of $\Omega$.
This proves the invariant.

At $t$ a free standby $c$ gives $\tau(y)+f(y)\le 2f(c)\le2m$.
Since $\cq_V\le f(y)+\theta+\detour_V$, the invariant yields
$\cALG+S_C\le F+2m+\theta+\detour_V$.
The diameter cut places a free endpoint within $e$ of the diameter pair,
so $\Omega_t\le m-\cl(X^\star)\le2e$. Averaging yields
$c_U\ge e-\langle F\rangle-\theta-\overline{\detour}_t
\ge\Omega_t/2-2.01B>B$.
\end{proof}

\subsection{Long recovery}\label{app:long}
\begin{proof}[Proof of Lemma~\ref{lem:long}]
It suffices to take $C_L\ge10^5$ and $W_1\ge10^4$.
Set $\omega=10^3 b_0$, so $k\omega\le B/100$.
The failed test gives $H_f\le9S_f<18b_0$,
$\overline{\detour}_f\le j_f/2\le b_0$ and $E_{f-1}\le b_0$.
Write $S_j^V=\sum_{y\in V_j}d(y,r_j)$. Lemma~\ref{lem:star} gives
$\langle S_f^V\rangle\le4H_f$. Any direct service at $f$ costs
at most $2\diam(V_f)$ more in joining excess than projection,
by exchanging two matching targets. Thus $E_f\le b_0+8H_f\le\omega$.
The cap and projections maintain $E\le B$.

\emph{Rejection requires an excursion.} Use $\varphi=v$ for $k\ge3$. For $k=2$ let $\varphi=d(c,\cdot)$
where $c$ is a free standby at $f$, used only in the proof.
With $\chi=d(r_f,\cdot)$, historical sites $x$ at $f$ satisfy
\[
 0\le m_f-\varphi(r_f)\le\omega,\qquad
 \chi(x)+\varphi(x)\le\varphi(r_f)+\omega.
\]
For two servers this is Lemma~\ref{lem:star}. For $k\ge3$, that lemma
gives $n(m_f-v(r_f))\le3H_f$ and $nu_f\le H_f$,
so \eqref{eq:radial-metric} bounds $\chi(x)+v(x)-v(r_f)$ by
$2(m_f-v(r_f))\le6H_f$.

Set $l_j=\sum_{f<h\le j}d(r_{h-1},r_h)$ and
$\mathcal X_j=l_j+\varphi(r_f)-\varphi(r_j)$, nondecreasing in $j$.
For the rejected proposal write $L(X)=\sum_{x\in X}\chi(x)$.
In a supporting matching for $h_f(C_i)$ let $b$ be paired with a server
that moved from $x$ to $z$ after $f$. Since
$\chi(z)\le\varphi(z)-\varphi(r_f)+\mathcal X_i$,
\[
 d(b,z)-d(b,x)\ge\varphi(z)-\varphi(b)-\chi(b)-\chi(x)
 \ge\chi(z)-\chi(x)-\mathcal X_i-\omega.
\]
Use the same matching at $f$ and $h_i\ge h_f$ to bound the work
increase below by $L(C_i)-L(C_f)-k(\mathcal X_i+\omega)$.
WFA movement plus this increase is at most $2l_i$ by round trips
from the preceding request. Reference movement pays at least
$L(V_i)-L(V_f)$, and
\[
 D(C_f,V_f)\ge L(C_f)-L(V_f),\qquad
 D(C_i,V_i)\le L(C_i)+L(V_i)-2\chi(r_i).
\]
Adding, using $l_i-\chi(r_i)\le\mathcal X_i$ and averaging gives
$B<E_i\le(k+2)\mathcal X_i+2k\omega$ for the proposal.
Since $k+2\le4\ell$, this implies
\begin{equation}\label{eq:excursion-lower}
 \ell\mathcal X_t\ge B/8 .
\end{equation}

\emph{One walk serves the interval.} Assume $Z<T_0$. Then $H_t/9\le S\le T_0+E_t+\overline{\detour}_t\le1.02B$, hence $H_t\le10B$.
At both $j=f,t$, $m_j\ge W_1B$ allows Lemma~\ref{lem:star}, so
$\langle S_j^V\rangle\le4H_j$ and $n(m_j-v(r_j))\le3H_j$.
If a final standby of a free lazy history at $t$ served in $[f,t]$,
its last such visit $z$ is its endpoint. It lies within $2H_t$ of
the witness $c_t$ of Lemma~\ref{lem:star} at $t$, so $d(z,r_t)\ge m_t-4H_t$.
Write $d_*=d(r_f,r_t)$. One reference server visits $z$ on each branch.
Routing every reference path from $r_f$ to $r_t$ by adding endpoint
edges gives
\[
 \begin{aligned}
 k(m_t-m_f)+2B
 &\ge\langle\cq_{V,t}-\cq_{V,f}\rangle\\
 &\ge d(r_f,z)+d(z,r_t)+\ell d_*-4(H_f+H_t)\\
 &\ge 2m_t+n(m_t-m_f)-4H_f-15H_t .
 \end{aligned}
\]
Here the upper bound uses $\langle\cq_V\rangle=km-H+\overline{\detour}$,
and $nd_*\ge n(v(r_t)-v(r_f))\ge n(m_t-m_f)-3H_t$.
This forces $2m_f\le153B$, impossible since $m_f\ge W_1B$.

Hence the terminal serving server handled the whole interval.
The prefix at $f$ is free, since any free endpoint can continue along
the same walk. Thus $l_t=m_t-m_f$. For any direct move, its fee
cancels the moved server's distance to the new request. Consequently
\begin{equation}\label{eq:long-distance-sum}
 \langle\cALG_t+S_{C_t}\rangle
 \le \langle\cq_{V,f}+S_f^V\rangle+E_f+kl_t
 \le km_t+2\omega.
\end{equation}

\emph{Two servers.} The final standby was also a free standby at $f$, within $2H_f$ of $c$.
Thus $\mathcal X_t\le m_t-\varphi(r_t)\le2e_t+2H_f$ by Lemma~\ref{lem:star}.
Equations~\eqref{eq:long-distance-sum} and \eqref{eq:excursion-lower}
give $c_U\ge e_t-2\omega\ge B/16-3\omega>T_0$, contradicting $Z<T_0$.

\emph{Three or more servers.} Use $J_t=\{r_t,o^\ell\}$ and abbreviate $v_t=v(r_t)$.
Take a lazy minimizer $X$ in \eqref{eq:cone-score}, possible by the
terminal relocation cancellation in \eqref{eq:paid-saving}.
Write $j'=\Sigma_X-v_t$ and $\xi=\cw_t(X)-\Sigma_X\ge0$.
Since $\cl(X)\ge\ell v_t-j'$ and $D(C_t,J_t)\le S_{C_t}+\ell v_t$,
\eqref{eq:long-distance-sum} gives
\begin{equation}\label{eq:long-cone}
 z_{J_t}\ge (2k-1)\xi+nj'-k(m_t-v_t)-2\omega.
\end{equation}
If this minimizing history also uses a single server in $[f,t]$,
then $\xi\ge\mathcal X_t$ by rooted displacement at $f$.
As $m_t-v_t=\mathcal X_t+m_f-v(r_f)$, the saving is at least
$\ell\mathcal X_t-(k+2)\omega>T_0$.
Otherwise a different server visited some $r_j$ in the interval.
Its path and the terminal serving path pay at least $v(r_j)+v_t$.
Thus $\xi+j'\ge v(r_j)\ge v(r_f)-\mathcal X_t\ge m_f-31B$,
since $\mathcal X_t\le m_t-v_t$ and $k(m_t-v_t)\le9H_t\le90B$.
Equation~\eqref{eq:long-cone} now pays $n(m_f-31B)-91B>T_0$.

Finally $v_t>u_t$, so the free serving server follows the peak walk.
The remaining radii total at most $u_t$, giving $D(J_t,X_t^\star)\le u_t$
and birth width at most $2e_t+2u_t\le4u_t$.
\end{proof}

\subsection{Transition invariants and termination}\label{app:invariants}
\begin{proof}[Proof of Lemma~\ref{lem:tracking-invariants}]
We maintain the reserves of Section~\ref{sec:controller}, the propagated
width bound needed by Lemma~\ref{lem:restricted}, and an absolute
bound $E_t\le C_0'j_t$.

\emph{Recovery pays the low reserve.} At first ordinary rejection $B=C_Wj_i$.
At long rejection the affordable exit failed and $E_{i-1}\le B$.
Projection preserves $E\le K_0B$.
During recovery the failed affordable-exit test gives
$j\le B/100$, by taking $C_{\rm aff}=100K_0$ and $C_W>100$.
Hence $\overline{\detour}\le j/2\le B/100$ as required by both recovery lemmas.
They and the selection rule give
$z\ge\max\{B/100,S-E-\overline{\detour}\}$ at every projected prefix.
Thus $S\le z+(K_0+1)B$ and $j/2\le z/2$.
Since $nu\le9S$ and $s\le(S+j/2)/K_*$, small $\tau_L$ and
large $K_*$ give $z\ge s+\tau_Lnu$.
Exit uses the last served prefix's costs even if the next allowance
jumps. Every selected source entering a later positive pool has birth
width at most $6u$, by Lemma~\ref{lem:scores} and the two recovery
lemmas, or is a previously retained source. Width propagates and $u$
is nondecreasing, verifying the width assumption in
Lemma~\ref{lem:restricted}.

\emph{Bounds at ordinary entrance.} Suppose ordinary waiting opens at $e'$ from a phase beginning
$f=s+1$. Its entering excess, mean deficit, and width after its first
update are at most $C_{\rm ent}(b_0+j_{e'})$.
For positive-cap overflow the proposed pool size exceeds $\nu k$.
Lemma~\ref{lem:restricted} gives $kp_s=O(b_0+j_{e'})$, with
constant depending only on the absolute $\nu_L$.
Also $ku_f=O(b_0)$, so the inherited width is at most
$6u_f=O(b_0)$. A new inward row has width at most $3u_t$ by
Lemma~\ref{lem:inward}.
At short zero-cap opening, $k<1/\nu_L$, $p_f<W_1C_Lkb_0$,
and $\ell e_f\le H_f=O(b_0)$. Thus
$m_f\le2p_f+e_f=O(b_0)$, with an absolute constant fixed after
$\nu_L$. Every retained table has width $O(km_f)$ on the new serving row, since
$\cw_f(X)\le km_f$ and $h_f(X)\ge-\Sigma_X\ge-km_f$.

At a certified entry, testing $B_h$ at a free endpoint bounds the
mean deficit by $(4k-2)m_s$, since its saving is nonnegative.
If entry follows an affordable long exit without a new certificate,
the low cap remains zero and all moves since the last certified origin
$v$ use the same WFA. Its deficit is nonincreasing, hence at most
$(4k-2)m_v\le(4k-2)m_s$. In a positive pool its increase is bounded by
\eqref{eq:restricted-deficit}. If the inward row is selected at $t$,
its new deficit is at most
$\langle \cALG_t+D(C_t,\mathcal K_t)\rangle-p_t+2u_t$.
Equation~\eqref{eq:radial-account} and the entry certificate at $\mathcal K_s$
bound this by $O(b_0+j_{e'})$. Its width is $O(u_t)$.
The excess bound is \eqref{eq:restricted-excess}, or $E_s\le b_0$
before service. An immediate peak exit needs only the deficit before
processing $f$.

\emph{Normalization and termination.} We show inductively that $b_0\le(C_{\rm aff}+1)j_{e'}$ at every
ordinary opening. Then $C_W\ge C_{\rm ent}(C_{\rm aff}+2)$ makes
the preceding bounds at most $D_{e'}$, verifying the remaining
hypothesis of Lemma~\ref{lem:ordinary}.
Initialization and affordable exits give $E\le C_{\rm aff}j$,
preserved in Copy. At a direct return on arrival $i$,
Lemma~\ref{lem:restricted} gives $nu_i/9\ge4x_i$ and $E_i\le x_i$.
While $j\le x_i$, subsequent Copy tests pass since
$S\ge nu/9\ge4x_i\ge2(E+j)$. Thus the next failure is normalized.

At a peak exit at last served prefix $s'$, use the unserved arrival's
allowance $j_*$ and set $D=C_Wj_*$, $F_*=D+E_{s'}+j_*$.
Feasibility and the accepted cap (or entry bound) give
$D\le F_*\le(K_0+2)D$ and $kp_{s'}>WF_*$.
WFA has not increased the deficit, so the retained certificate pays
at least $b_{s'}-D\ge(1/2-1/W)km_{s'}\ge km_{s'}/3$,
using $b\ge\ell m$. This is high reserve, even if the first waiting
request is unserved. Until the next failed Copy, $E\le F_*$, hence
$b_0\le F_*+j_f$.
Once $j\ge F_*$, normalization is restored.
While $j<F_*$, positive high-cap overflow would give
$\nu_HW F_*<h_ip_f\le3C_{\rm pool}F_*$, impossible if
$W>3C_{\rm pool}/\nu_H$.
A zero high cap has $k<1/\nu_H$ and
$B=C_Lkb_0<2C_LkF_*$. Taking $W>2W_1C_L/\nu_H^2$ forces
$p_f\ge p_{s'}>WF_*/k>W_1B$, hence long service, whose exits
are affordable. Direct return also normalizes the next opening.
This proves the induction.

A genuine failed entrance has $b_0>0$, so an ordinary wait has
$j_{e'}>0$ and $F_*>j_*$. The same exclusions force service on
an immediate peak-exit arrival. All other immediate exits either
serve or reach a normalized ordinary wait. Its immediate peak exit
has just been handled. Thus reprocessing is bounded.
During ordinary waiting $E\le K_0C_Wj$. After peak exit,
the pool bound and long cap give $E=O(F_*+j)=O(j)$ because
$F_*\le(K_0+2)C_Wj_*$ and $j\ge j_*$.
After a normalized entrance they give $E=O(j)$ directly
(at zero cap $k<1/\nu_L$). Copy and recovery projections do not
increase $E$. Therefore $E_t\le C_0'j_t$ for an absolute $C_0'$.

\emph{One certified origin for robustness.} Every projected or restricted prefix has a certificate paying $s_t$.
At a restricted terminal prefix use the better retained or inward
bound from Lemma~\ref{lem:restricted}. Overflow realizes that choice.
Before every uninterrupted WFA stretch there is an origin $v$ with
$z_v\ge(\lambda m_v-g)/K_*$.
An affordable long exit keeps this origin. Its low cap stays zero
until another selection, and failed admissions preserve the same
WFA. An ordinary peak exit recertifies the retained table.
\emph{Fixing the constants.} First fix the geometric, cover, and direct-return constant $K_R$.
Choose small $\tau_H,\gamma$ for restricted service.
Fix $C_L,W_1$, and then $W$ using high-cap parameters only.
Take $K_0$ after $W$, set $C_{\rm aff}=100K_0$, then choose
$\tau_L>0$, $C_{\rm ent}$, and $C_W>100$ as above.
Finally take $K_*$ large.
\end{proof}

\section{A cubic implementation}\label{sec:implementation}
\begin{proposition}\label{prop:implementation}
All tests and moves at arrival $t$ require $O((t+k)^3)$ arithmetic
operations and distance queries in the unit-cost exact-arithmetic model.
\end{proposition}
\begin{proof}
The scalar scores in \eqref{eq:scores} and \eqref{eq:recovery-scores}
use distances and work values. The algorithm never evaluates $Q$, $G$,
$B_h$ or the determinant potential.

\emph{One assignment for a work value.} For work on a word with $h$ source rows, match sources and requests
on the left to requests and terminal slots on the right. Sources pay
their row cost. Requests connect to later requests or terminals at
metric distance. Free terminal slots accept a request for zero, or an
empty source path for its minimum row cost. Perfect matchings correspond
to $h$ chronological walks after shortcutting and take
$O((t+k)^3)$ operations.
For free full work, the endpoints of a minimum assignment form
a free lazy endpoint. Indeed projecting onto the walks yields a lazy
path whose cost plus its distance to that endpoint is at most the free
optimum. The distance is therefore zero.

Full work uses distance sources at $C_0$ and adds $g$. Local work uses
root sources. A cone uses its apex sources, and the inward table uses
the sources at the end of Appendix~\ref{sec:determinant}. Extend the
source rows from birth sites to later sites by taking the minimum of
row cost plus distance. Condition a fresh cone or inward table by
including the birth request before its suffix. This realizes the
historical serving envelope because all other assignments can route
through birth sites. A constant shift is immaterial to move selection.

\emph{One assignment for a move.} On a hit stay put. On a miss solve for $h_i(C_{i-1})$. The last
request on the left must match a terminal occurrence $x$. Replacing
that terminal by $r_i$ decreases this matching's cost by $d(x,r_i)$.
Lipschitzness gives the reverse bound, so moving $x$ to $r_i$ attains
the WFA minimum. This also works for the local pool when its physical
configuration differs from the root sources.

\emph{One assignment problem for all pool sizes.} For a local word $x_1,\ldots,x_b$, singleton walks cost
$V=\sum_jv(x_j)$. Linking $i<j$ changes this by
$d(x_i,x_j)-v(x_j)$. Links with distinct starts and ends form a bipartite
matching, hence disjoint chronological paths. If $M_a$ is the minimum
cost of $a$ links, the optimum with $h$ roots is
\[
 V+\min_{a\ge\max\{0,b-h\}}M_a.
\]
Successive shortest augmentations compute all cardinalities. Optimality
at size $a$ excludes negative residual cycles. The difference to an
optimum of size $a+1$ splits into an augmenting path and cycles.
Shortest-path potentials, initialized on the acyclic empty network,
allow each dense shortest-path computation in $O((b+1)^2)$ operations.
Thus one $O((b+1)^3)$ computation determines $c_{fi}$.

The rule in Section~\ref{app:cover} queries only the active window.
A new window has size parameter one and needs no matching.
The score calculations, branch projections, WFA steps and work
queries require only a bounded number of assignments, by
Lemma~\ref{lem:tracking-invariants}. Computing the largest historical
triangle perimeter by enumeration fits the same cubic bound.
\end{proof}

\section{Prediction errors and additional lower bounds}\label{app:error}
\subsection{Prefix excess and cumulative configuration error}\label{app:separation}
\begin{proof}[Proof of the example in Proposition~\ref{prop:errors-main}]
Start two servers at zero. Request $4$, then $n^2$ distinct points in increasing order from $2$ to $3$ inclusive, then $n\ge5$. The predictor uses one server throughout. An optimum leaves the first server at $4$ while the second serves $[2,3]$, then moves the first to $n$, paying $n+3$.

To see optimality, suppose a lazy path moves the first server left. Its cost equals the sum of the final positions plus twice the total leftward movement. If it moves from $4$ to $2$, the total cost is therefore at least $n+4$. If the move occurs later, both servers finish at or above $2$ and the leftward movement is at least one, again giving a lower bound of $n+4$.

At each intermediate request $x$, the predictor and every lazy optimum have both paid $4+x$, with configurations $\{0,x\}$ and $\{x,4\}$ at distance $4$. At the last request the predictor pays $n+4$ in total and the configuration distance is $3$. Thus $\pre=1$ and $\eta=4n^2+3$.
\end{proof}

\subsection{A single incorrect index}\label{app:one}
\begin{proposition}\label{prop:single}
For every $k\ge2$, a single incorrect index can force an exactly consistent algorithm to incur expected cost at least $\OPT+\pre$ on an input with $\pre=\eta>0$. The ratio $\pre/\OPT$ can be arbitrarily small.
\end{proposition}
\begin{proof}
Start all $k$ servers at zero on the line. Request $3,1$ with advice $1,1$. By \eqref{eq:projection} we may assume laziness. First append repeated sweeps of $\{1,-1,\ldots,-(k-1)\}$. The predictor sends a fresh server to each negative site, paying $5+\binom{k}{2}$ in total. With more sweeps than this cost, every optimum covers the set. Returning the first server to $1$ costs $5$ through step two and leaves $\binom{k}{2}$ to pay. A fresh dispatch costs $4$ through step two but leaves at least $3+\binom{k}{2}$ by the change in coordinate sum. Exact consistency forces the return almost surely.

Now replace the sweeps by $h>3$ followed by copies of $1$ to the same horizon. After the forced return, serving $h,1$ costs at least $h$ more. Moving from $1$ to $h$ saves one unit on the trip out and costs one unit to cover $1$ again. The optimum uses $(1,2,1,2,\ldots)$ and pays $h+1$. For advice $(1,1,1,2,\ldots)$ the distances to the optimum are $0,3,1,0,\ldots$ and the prefix excesses are $0,1,3,4,\ldots$. Thus $\EE[\ALG]-\OPT\ge4=\eta=\pre$. Varying $h$ makes the error arbitrarily small relative to $\OPT$, and scaling the line gives any error magnitude.
\end{proof}

\subsection{Tight predictions}\label{app:tight}
\begin{proposition}
When $q_T=w_T(P_T)$, the algorithms of Theorems~\ref{th:det} and~\ref{th:rand} satisfy $\EE[\ALG]\le(1+\epsilon)q_T$.
\end{proposition}
\begin{proof}
If the prediction is tight at $T$, all its prefixes are tight. Apply Lemma~\ref{lem:cover} with $P$ as the tight comparator and zero prefix discrepancy. Thus $L_T=\detour_T=0$, and \eqref{eq:refined-main} gives $\EE[\ALG]\le(1+\epsilon)q_T$ even if $q_T>\OPT$.
\end{proof}

\subsection{Lower bounds for the final excess}

\begin{mainthm}[Final cost excess]\label{th:positive}
Suppose a $(2k-1)$-robust algorithm guarantees
\begin{equation}\label{eq:final-promise}
 \EE[\ALG]\le(1+\epsilon)\OPT+C_{\rm cost}\fin .
\end{equation}
At $\epsilon=0$ it needs $C_{\rm cost}\ge k-1$. For $k\ge3$ and $0<s\le1/8$, it requires
\[
 C_{\rm cost}\ge\frac{k-1}{2+12ks},\quad
 s=\begin{cases}k\epsilon&\text{deterministic},\\
 \sqrt{k\epsilon}&\text{randomized}.\end{cases}
\]
\end{mainthm}

The direct guarantee $\EE[\ALG]\le(1+\epsilon)q_T$ sets $C_{\rm cost}=1+\epsilon$ in \eqref{eq:final-promise}.

\begin{mainthm}[Direct comparison]\label{th:direct}
For $k\ge2$, any $r$-robust algorithm satisfying $\EE[\ALG]\le(1+\epsilon)q_T$ on every input must satisfy
\[
 r=\Omega\bigl(k\log(1/(k\epsilon))\bigr)
 \quad\text{as }k\epsilon\downarrow0.
\]
A deterministic algorithm needs $r=\Omega(1/\epsilon)$ in this regime. At $\epsilon=0$ no finite ratio is possible even with randomization. These bounds hold on the integer line with a common start and known horizon.
\end{mainthm}

\subsection{A second change of demand}\label{sec:twofork-main}
We extend the instances from Section~\ref{sec:limit}. After the requests move from the far set to the near set, they either stay near or return to the far set. Robustness on the first continuation limits the algorithm's movement near the origin. The second continuation then forces it to pay for sending servers back. Repeating the last request gives both inputs the same horizon.

Carry over $a$, $V$, $U$, $v$ and $\lambda$ from the proof of Theorem~\ref{th:limit}. Use $s=k\epsilon$ for deterministic algorithms and $s=\sqrt{k\epsilon}$ for randomized ones, as in Theorem~\ref{th:positive}. Select a far prefix such that
\begin{equation}\label{eq:choose}
 \lambda/a\le s+O(1/a),\qquad
 \EE v\le(k-1)s+O(1/a).
\end{equation}
Use the deterministic coverage time from Section~\ref{sec:limit}, or take the sweep of least expected vacancy for $\theta=s$. At zero slack the first sweep suffices. Selection uses only the policy's distribution.

Let $m\in\{k-1,k\}$, and sweep the near sites $0,\ldots,m-1$ in alternating directions, starting in increasing order. If $m=k-1$, end each sweep with a request for $a+1$ as in $U$. If $m=k$, request only near sites. The predictor shuttles the server from $a+k$ through the near sites and leaves the others in place. Let $M_j$ count \emph{all moves} in these $j$ sweeps, and $v'_j$ the vacant near sites at their end. Each final vacancy requires a distinct departure, so
\begin{equation}\label{eq:moves}
 v'_j\le M_j-M_{j-1},\qquad M_0=0.
\end{equation}

\begin{lemma}[Movement on the two continuations]\label{lem:two-cont}
For $m=k-1$ put $b_m=1$ and for $m=k$ put $b_m=2$. If the algorithm is $r$-robust, then on the continuation that stays near,
\begin{equation}\label{eq:near-budget}
 \frac{\EE M_j}{a}
 \le r(b_m+s)-k-m+2(k-1)s+O(1/a).
\end{equation}

If the requests instead return to descending sweeps of $V$ immediately after near sweep $j$, then
\begin{align}
 \EE[\ALG] &\ge (k+2m-2\EE v-2\EE v'_j)a+\EE M_j-O(1),\label{eq:returnLB}\\
 q_T &\le (k+2)a+(m-1)j+O(1).\label{eq:returnQ}
\end{align}
These bounds hold uniformly for $1\le j\le ta$ for each fixed $t>0$. The prefixes used in \eqref{eq:near-budget} and \eqref{eq:returnLB} give the algorithm identical observations through sweep $j$.
\end{lemma}
\begin{proof}
Count one unit per move. A crossing between the two regions pays at least $a-k-1$ more than this unit. On a long near continuation at least $m-v$ inward crossings are necessary. If coverage never occurs, the remaining tail alone exceeds that crossing charge. Offline, one server serves the far prefix. It stays at $a+1$ if $m=k-1$ and returns home if $m=k$. The offline cost is therefore at most $(b_m+s)a+O(1)$. Including the initial $k-v$ dispatches, the algorithm pays at least $(k+m-2v)a+M_j-O(1)$. Applying robustness and \eqref{eq:choose} gives \eqref{eq:near-budget}.

Now switch back to a long sequence of descending sweeps of $V$ immediately after near sweep $j$. At least $m-v'_j-v$ inward and $m-v'_j$ outward crossings are required. If $V$ is never covered, the unused tail pays the outward charge. The predictor sends only one server back. Adding the initial dispatches and applying \eqref{eq:choose} proves \eqref{eq:returnLB}. The predictor pays for the far dispatches, two crossings and at most $(m-1)j+O(1)$ units within the near set, giving \eqref{eq:returnQ}.
\end{proof}

\begin{proof}[Proof of Theorem~\ref{th:positive}]
Set $r=2k-1$ and $m=k-1$. At $\epsilon=0$, \eqref{eq:near-budget} gives $\EE M_j=O(1)$. With $j=\lfloor\sqrt a\rfloor$ the near set together with $a+1$ is covered with probability $1-o(1)$, since otherwise $M_j\ge j$. It follows that $\EE v'_j=o(1)$. On the returned input $\OPT=ka+O(1)$, by filling $V$ from $U$ after serving the far prefix with one server. Thus the expected excess is at least $2(k-1)a-o(a)$, while $\fin\le2a+o(a)$. This proves $C_{\rm cost}\ge k-1$.

For $0<s\le1/8$ and $k\ge3$, \eqref{eq:near-budget} gives $\EE M_j/a\le4ks+o(1)$. Take $h=\lfloor12ksa/(k-2)\rfloor$ and choose the sweep with smallest expected vacancy among the first $h$. By \eqref{eq:moves}, $\EE v'_j\le(k-2)/3+o(1)$. On the returned input,
\[
 \OPT\le (k+s)a+O(1),\quad
 \fin\le(2+12ks)a+O(1).
\]
The first bound follows by serving the far prefix with one server, covering $U$, then filling $V$. For the second use $\OPT\ge ka$ and \eqref{eq:returnQ}. Using \eqref{eq:returnLB} and dividing by $a$ gives, in the limit,
\begin{align*}
 (2+12ks)C_{\rm cost}
 &\ge 2(k-1)(1-s)-2(k-2)/3\\
 &\qquad -k\epsilon-(1+\epsilon)s\ \ge\ k-1 .
\end{align*}
Here $k\epsilon\le s\le1/8$ and $\epsilon\le s/3$.\end{proof}

\subsection{Direct comparison with the predicted cost}\label{sec:direct-main}

\begin{proof}[Proof of Theorem~\ref{th:direct}]
Set $m=k$ and compare the cost on the returned word with its predictor.

\emph{Randomized policies.} Use $s=\sqrt{k\epsilon}$. Put $p=(k-1)(1+\epsilon)$ and $Y_j=pj-\EE M_j$. Comparing \eqref{eq:returnLB} with $(1+\epsilon)$ times \eqref{eq:returnQ} gives
\[
 2\EE v'_j\ge 2p-3k\epsilon-2(k-1)s-Y_j/a-O(1/a).
\]
By \eqref{eq:moves}, $\EE v'_j\le p-Y_j+Y_{j-1}$. It follows that
\[
 (1-1/(2a))Y_j\le Y_{j-1}+(3k\epsilon+2(k-1)s)/2+O(1/a).
\]
Iterate from $Y_0=0$. For each fixed $t>0$ and $j=\lfloor ta\rfloor$, the geometric sum gives
\begin{equation}\label{eq:geo}
 \liminf_{a\to\infty}\frac{\EE M_j}{a}
 \ge pt-(3k\epsilon+2(k-1)s)(e^{t/2}-1).
\end{equation}
At $\epsilon=0$ the right side is $(k-1)t$. This contradicts \eqref{eq:near-budget} for large $t$ at any finite $r$. For $0<k\epsilon<1$ take $t=\log(1/(k\epsilon))$. The subtracted term is $O(k)$, proving the claimed lower bound by \eqref{eq:near-budget}.

\emph{Deterministic policies.} For $\epsilon>0$ take the first fork at full coverage of $V$. Alternate requests at $0,1$ for $\lfloor a/\epsilon\rfloor$ steps, using the predicted label from $a+k$. When a second operating server arrives there on step $j$, switch to descending sweeps of $V$. The first server had to shuttle for $j-2$ steps. The policy pays at least $(k+4)a+j-O(1)$, while the predictor pays at most $(k+2)a+j+O(1)$. This contradicts direct comparison when $(k+2)\epsilon<1$ and $a$ is sufficiently large. Thus the policy must shuttle throughout the block. The offline cost of ending with repetitions of the last site is at most $(2+k\epsilon)a+O(1)$, proving $r=\Omega(1/\epsilon)$. The deterministic simulation fixes the input before execution.
\end{proof}

\section{A sharper randomized lower bound}\label{sec:sharp}
\begin{proposition}
For any randomized $(1+\epsilon)$-consistent algorithm with robustness $r\le2k-1$, let $\Gamma=2k-1-r$ and $p=r(k-1)$. Then
\[
 \Gamma<2p,\qquad -\Gamma-2p\log(1-\Gamma/(2p))\le k\epsilon.
\]
\end{proposition}
\begin{proof}
Take the alternating sweeps in Section~\ref{sec:limit}.
Put $y_j=\EE W_j/a$ with $y_0=0$. The vacancy count and
\eqref{eq:fork-main} give
\[
 2a(y_j-y_{j-1})\ge 2\EE v_j\ge
 \Gamma-pj/a+y_{j-1}-O(1/a).
\]
Iterate this affine recurrence up to $j=\lfloor ta\rfloor$.
Subtracting $pj/a+2p-\Gamma$ from $y_j$ gives a recurrence
with multiplier $1+1/(2a)$ and additive error $O(a^{-2})$.
Equation~\eqref{eq:budget} then gives
\[
 k\epsilon\ge (\Gamma-2p)(e^{t/2}-1)+pt
\]
for every fixed $t\ge0$. The right side is unbounded for $\Gamma\ge2p$.
Otherwise it is maximized at $t=-2\log(1-\Gamma/(2p))$, proving the claim.
\end{proof}

\end{document}